\PassOptionsToPackage{table,xcdraw,dvipsnames}{xcolor}
\documentclass{article} 
\usepackage{jsteam/jsteam}  

\setsidemargins{1.2in}
\labmasthead[36pt]{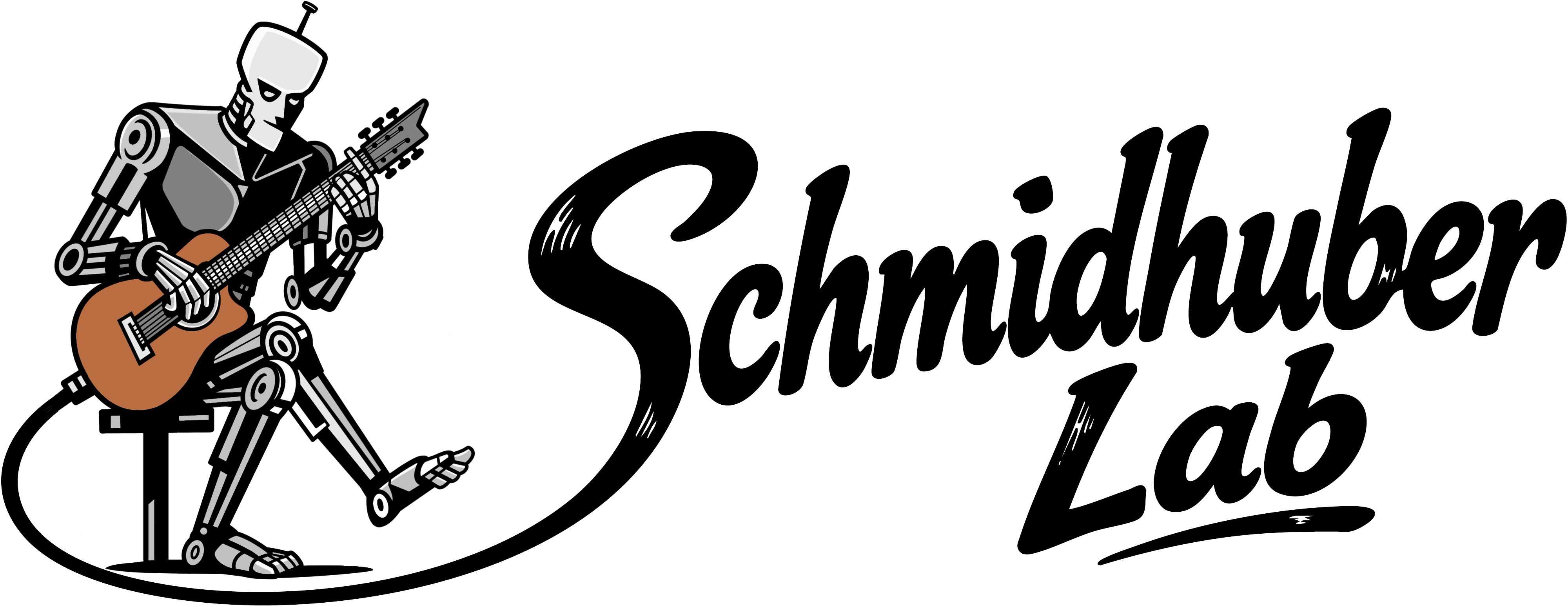}

\usepackage{amsmath,amsfonts,bm}

\def\eqref#1{equation~\ref{#1}}

\def\1{\bm{1}}

\def\vv{{\bm{v}}}

\DeclareMathAlphabet{\mathsfit}{\encodingdefault}{\sfdefault}{m}{sl}
\SetMathAlphabet{\mathsfit}{bold}{\encodingdefault}{\sfdefault}{bx}{n}

\newcommand{\laplace}{\mathrm{Laplace}} 

\usepackage{hyperref}
\usepackage{url}
\usepackage{booktabs}
\usepackage{caption}
\usepackage{subcaption}
\usepackage{graphicx}
\usepackage{multirow}
\usepackage{xcolor}
\usepackage{amsmath}
\usepackage{amsthm}
\usepackage{amssymb}
\usepackage{amsfonts}
\usepackage{stmaryrd}
\usepackage{enumitem}
\usepackage{algorithm}
\usepackage{algpseudocode}
\usepackage{fontawesome5}
\usepackage{adjustbox}
\usepackage{wrapfig}
\usepackage{tabularx}
\usepackage{array}
\usepackage{makecell}
\usepackage[T1]{fontenc}
\usepackage[utf8]{inputenc}
\usepackage{listings} 

\lstdefinestyle{prompt}{basicstyle=\ttfamily\footnotesize,columns=fullflexible,keepspaces=true,breaklines=true,breakatwhitespace=true,breakindent=1.5em,postbreak=\mbox{\textcolor{gray}{$\hookrightarrow$}\space},frame=single,rulecolor=\color{gray},framerule=0.4pt,xleftmargin=0.5em,xrightmargin=0.5em,aboveskip=0.6\baselineskip,belowskip=0.6\baselineskip,showstringspaces=false}

\newcolumntype{Y}{>{\centering\arraybackslash}X}

\definecolor{candypink}{rgb}{1.0, 0.41, 0.71}
\definecolor{metablue}{rgb}{0.2, 0.4, 0.8}
\definecolor{phthaloblue}{rgb}{0.0, 0.15, 0.45}
\definecolor{green(ncs)}{rgb}{0.0, 0.62, 0.42}
\definecolor{lightwheat}{rgb}{1.0, 0.98, 0.82}
\definecolor{rosepink}{HTML}{F4A7B9}
\definecolor{skyblue}{HTML}{A7C7E7}
\definecolor{palatinateblue}{rgb}{0.15, 0.23, 0.89}

\usepackage{titletoc}
\usepackage{upquote}
\usepackage[most]{tcolorbox}

\title{Looped-RSI: When the Consolidated Whole is Greater Than The Sum of Its parts}

\author{
    Firas Laakom\authornote{*}{Equal contribution.} \and
    Li Nanbo\authornote{*}{} \and 
    Piotr Pi\k{e}kos \and
    Yimeng Chen \and
    Yifan Xu \and
    Mateusz Ostaszewski \and
    Wenyi Wang \and
    J\"{u}rgen Schmidhuber 
}
\affiliation{King Abdullah University of Science and Technology (KAUST)}

\shorttitle{Looped-RSI} 

\newif\ifshowtmp
\showtmptrue

\ifshowtmp

\newcommand{\nanbo}[1]{\textcolor{blue}{({Nanbo:} #1)}}
\newcommand{\wenyi}[1]{\textcolor{pink}{({Wenyi:} #1)}} 
\newcommand{\yimeng}[1]{\textcolor{orange}{{Yimeng:} #1)}}
\newcommand{\piotr}[1]{\textcolor{red}{({Piotr:} #1)}}
\newcommand{\firas}[1]{\textcolor{red}{({Firas:} #1)}}
\newcommand{\yifan}[1]{\textcolor{cyan}{({Yifan:} #1)}}
\newcommand{\yuhui}[1]{\textcolor{teal}{({Yuhui}: #1)}}
\newcommand{\yanning}[1]{\textcolor{blue}{({Yanning}: #1)}}

\else

\newcommand{\nanbo}[1]{}
\newcommand{\wenyi}[1]{}
\newcommand{\yimeng}[1]{}
\newcommand{\piotr}[1]{}
\newcommand{\firas}[1]{}
\newcommand{\yifan}[1]{}
\newcommand{\yanning}[1]{}
\newcommand{\yuhui}[1]{}
\newcommand{\juergen}[1]{}

\fi

\begin{document}

\maketitle

\begin{abstract}
Recursive self-improvement (RSI) increasingly relies on branching search over populations of self-modified agents. We identify two structural limitations of this paradigm. First, useful progress can become fragmented across lineages: a population may accumulate complementary discoveries that are not jointly realized by any individual agent. Second, task capability and self-improvement capability are inherited together even though they require different forms of feedback. We introduce \textbf{Looped-RSI}, which augments branching self-improvement with periodic population-level consolidation. Rather than selecting only among existing agents, Looped-RSI reasons over the evidence accumulated across the population to construct a successor, while separately consolidating the improver according to the quality of the descendants it produces. Across several interactive environments, using both Qwen and {Gemini} models, Looped-RSI produces stronger self-improvement trajectories {at comparable or lower total inference cost, reaching up to \textbf{9.9$\times$} higher best scores than HyperAgent.} We further show that consolidation can recover substantial progress from populations in which every individual agent receives zero reward, and that the resulting improvers transfer effectively to previously unseen environments. These results suggest that recursive progress need not reside in a single lineage or a single agent state, but can emerge across the search process and be made heritable through consolidation.
\end{abstract}

\section{Introduction}

Recursive self-improvement (RSI) rests on the possibility that improvements made by an intelligent system can enable further improvements, allowing progress to compound over time \citep{schmidhuber1987selfreferential,schmidhuber2003godel}. Recent approaches pursue this goal through open-ended search over populations of self-modified agents \citep{zhang2026dgm,wang2026hgm,liu2026mgm,iacob2026rqgm,zhang2026hyperagents}. Rather than committing to a single trajectory, these methods branch repeatedly, preserving alternative modifications as potential stepping stones for future improvement. This is a natural strategy for open-ended search, where the value of a modification may become apparent only through its descendants~\citep{wright1932roles,lehman2011abandoning}.

Yet, the same branching mechanism that protects search from premature commitment creates an inheritance bottleneck.  As exploration diverges, useful progress can become \emph{fragmented across lineages}. One branch may discover a promising strategy but fail to implement it correctly; another may develop a complementary mechanism; a third may reveal through failure that an apparently plausible direction should be avoided. 
In other words, these discoveries remain present somewhere in the search tree, but they are embedded in different nodes. Moreover, the value of a partial discovery need not be reflected in the reward of the node that contains it. A population can therefore accumulate meaningful progress even when no individual agent jointly realizes that progress, and even when candidate-level evaluation provides little indication of where it resides.

\begin{figure}
\begin{center} 
    \includegraphics[width=0.96\textwidth]{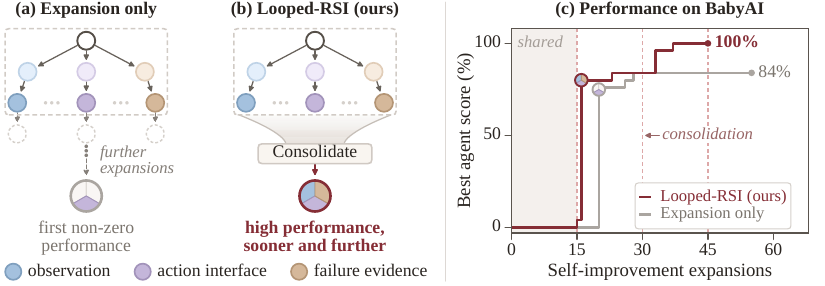}
  \end{center}
\caption{
{The consolidated whole is greater than the sum of its parts.
Color marks useful population findings.
(a) Expansion-only RSI scatters useful progress across separate lineages;
the first non-zero agent appears only after further expansions.
(b) Looped-RSI {can consolidate progress distributed across agents that each receive zero reward into a successor with high task performance}.
(c) Comparison with HyperAgent~\citep{zhang2026hyperagents}.
Dashed lines mark consolidation every $15$ expansions.
{In the online Looped-RSI trajectory, the first task-agent consolidation reaches 4\%, while the consolidated improver produces an 80\% agent in the immediately following expansion.}}
}
  \label{fig:motivation}
\end{figure}

We observe a striking instance of this phenomenon in a sparse-reward interactive BALROG~\citep{paglieri2025balrog} environment. Open-ended RSI \citep{zhang2026hyperagents} produces a search tree in which \emph{every generated agent receives zero task reward}. Candidate-level evaluation therefore indicates no progress and provides no basis for identifying a useful lineage. Nevertheless, as illustrated in Figure~\ref{fig:motivation}, consolidating exactly the same population, \textbf{without further branching,} can produce an agent with up to 80\% accuracy \footnote{The analysis of this consolidation is presented in Appendix \ref{app:consolidation_analysis}}. {The population had therefore accumulated actionable progress distributed across unsuccessful branches, even though no individual agent expressed that progress. This reveals a critical limitation of lineage-based inheritance}. Existing RSI methods may use archive-wide information to guide selection or future modification \citep{wang2026hgm,zhang2026hyperagents,liu2026mgm}, but each realized descendant is still produced by modifying an existing agent state. When complementary progress is distributed across different trajectories, selecting another parent cannot by itself make that progress jointly heritable. The relevant question is therefore not only \emph{which agent should the search continue from}, but also \emph{what has the search collectively learned}

Furthermore, branching RSI introduces a credit-assignment problem \emph{within} individual nodes. In systems such as HyperAgent \citep{zhang2026hyperagents}, a node contains both a task agent and the mechanism responsible for improving it. These two components are inherited together, yet node-level reward primarily evaluates only the first: how well the current task agent performs. This creates a mismatch between the signal used for selection and the state that is propagated, akin to the performance-metaproductivity mismatch identified by HGM \citep{wang2026hgm}, but located inside the node rather than between nodes. A node may achieve high task reward because it contains a strong task agent while simultaneously carrying an ineffective improver; selecting that node propagates both. Conversely, a weak task agent may contain an improver that would generate substantially better descendants, but its value can remain hidden behind the node's poor current reward. Current \emph{capability} and future \emph{improvability} are therefore coupled inside the same unit of inheritance even though they answer different questions and require different feedback.

We introduce \textbf{Looped-RSI}, a recursive self-improvement paradigm designed around these two observations. Across nodes, it introduces \emph{population-level consolidation}: a many-to-one operation that reasons over modifications, evaluation outcomes, behaviors, failures, and self-improvement traces accumulated across multiple trajectories to construct a new shared successor. Consolidation is not a mechanical union of agents; it can preserve, discard, or complete discoveries according to the evidence produced during search. The resulting successor becomes the starting point for subsequent exploration, allowing progress to compound across lineages rather than only along them. Within each node, Looped-RSI separates the consolidation of \emph{task capability} from the consolidation of \emph{self-improvement capability}. Task agents can be evaluated directly by what they achieve. Improvers cannot: their quality lies in the agents they produce. We therefore consolidate alternative improvers using evidence from their descendants and compare them from the same task-agent state. Hence, task capability is credited by current performance, while self-improvement is credited by its effect on future agents. Together, these two operations change the role of a branching RSI population. The search tree is not only a collection of candidate states from which another parent must be selected; it is also a record of what the self-improvement process has discovered. Looped-RSI periodically converts this accumulated \emph{search state} back into the \emph{agent state} inherited by future search.

Our main contributions are:
\begin{itemize}

\item We identify two structural limitations of population-based RSI:
\emph{fragmented progress across nodes}, where complementary discoveries remain distributed across separate lineages, and \emph{credit coupling within nodes}, where task agents and meta-agents are inherited together despite requiring different feedback.

\item We introduce \emph{Looped-RSI}, which periodically consolidates population-level search evidence into a shared successor. Across nodes, it synthesizes task capability from discoveries distributed across trajectories; within nodes, it consolidates the improver, i.e., meta-agent, separately and evaluates it through the descendants it produces.

\item We show that consolidation changes both current capability and future self-improvement. {Across Qwen and Gemini models on BabyAI, Crafter, and MiniHack, Looped-RSI reaches substantially stronger agents than HyperAgent}. The resulting improvers also transfer substantially better to unseen environments.
\end{itemize}

\section{Looped-RSI}
\label{sec:method}

Our proposed framework Looped-RSI augments standard RSI self-improvement branching with a periodic consolidation step designed around the two limitations identified above. \emph{Across nodes}, useful progress may be fragmented across different branches and never appear jointly in a single agent. \emph{Within nodes}, the task agent and its improver are inherited together even though they require different forms of feedback. Looped-RSI addresses these two problems separately.

Let the agent at the beginning of round \(r\) be
\[
S_r = (\pi_r,\mu_r),
\]
where \(\pi_r\) is the task agent and \(\mu_r\) is the improver responsible for generating future modifications. Starting from \(S_r\), the underlying branching RSI procedure performs \(N\) self-improvement expansions, which we call $\operatorname{Explore}$,
\[
\mathcal{A}_r
=
\operatorname{Explore}(S_r,N),
\]
producing a set of descendant nodes \(\mathcal{A}_r\) including
the round root \(S_r\) together with their modifications, evaluations, behaviors, and self-improvement traces.

Looped-RSI then consolidates information from this round with $\operatorname{Consolidate}$ operation into a new single agent
\[
S_{r+1} = (\pi_{r+1},\mu_{r+1}) = \operatorname{Consolidate}(\mathcal{A}_r)
\]
which becomes the starting point for the next round.

\subsection{Across Nodes: Consolidating Fragmented Progress}
\label{sec:across-nodes}

Branching exploration may discover complementary capabilities along different trajectories without ever combining them in a single node. Looped-RSI therefore reasons over the full population produced during the round before deciding what should be carried forward. {
The distinction is one of \emph{inheritance}, not merely information access:
an improver in ordinary branching search in HyperAgent may inspect evidence from other
branches, but each new descendant is still instantiated by modifying a
single parent state. Consolidation instead constructs a new state that can
jointly inherit progress discovered along multiple lineages.}

We first choose a high-performing state as the \emph{reference state}. Let
\[
v_r^\star
=
\operatorname*{arg\,max}_{v\in\mathcal{A}_r}
\widehat{J}(\pi_v),
\]
and define
$
S_r^\star
=
S_{v_r^\star}
=
(\pi_r^\star,\mu_r^\star),
$
where \(\widehat{J}\) denotes measured task performance. The reference agent provides a strong starting point for consolidation, but consolidation is not restricted to the capabilities already present in that agent.

For every node \(v\in\mathcal{A}_r\), we collect evidence describing both what changed and what happened after that change. We write
\[
e_v
=
(\Delta_v,y_v,b_v,h_v),
\]
where \(\Delta_v\) contains the node's ancestry and modifications, \(y_v\) contains aggregate and fine-grained evaluation results, \(b_v\) summarizes its behavior during evaluation, and \(h_v\) contains the self-improvement trace that motivated the modification. The evidence available from round \(r\) is
\(
E_r
=
\{e_v \mid v\in\mathcal{A}_r\}.
\)

Crucially, \(E_r\) includes unsuccessful nodes. A low or zero task score does not imply that every mechanism introduced by that node is useless. A node may discover a valid action interface but fail to use observations correctly, implement a useful capability but never invoke it, or reveal through failure that a particular strategy is invalid. Such information may only become useful when considered together with discoveries from other branches.

{
Consolidation is implemented as an \emph{agentic synthesis} step rather than a deterministic patch-merging rule. Given the reference agent and the population evidence, an LLM inspects the implementations and their measured outcomes, reasons about which changes are supported by the evidence, and edits the reference into a coherent successor. Using \(E_r\), the task consolidator proposes
}
\[
\widetilde{\pi}_{r+1}
=
C_{\mathrm{task}}
\left(
\pi_r^\star,E_r
\right).
\]

The consolidator may retain useful mechanisms, discard unsupported changes,
repair partially correct implementations, complete unfinished capabilities,
or combine complementary discoveries from different nodes.
{
Conflicting or redundant changes can likewise be resolved during synthesis
according to the evidence accumulated across the population.
}
The goal is therefore not to select one existing node or mechanically merge
patches, but to construct a single coherent task agent from evidence
distributed across the population.

The proposed task agent is then evaluated using the same task protocol used during exploration. If it satisfies the required validity checks and does not reduce measured task performance relative to the reference agent, it becomes \(\pi_{r+1}\); otherwise, the reference task agent is retained. The exact acceptance rule is given in Appendix~\ref{app:task-consolidation-details}. This stage directly addresses \emph{fragmented progress across nodes}: capabilities discovered in separate branches can become combined in the task agent used to start the next round.

\subsection{Within Nodes: Decoupling Capability from Improvability}
\label{sec:within-nodes}

A separate credit-assignment problem arises within each node. A node contains both a task agent \(\pi\) and an improver \(\mu\), yet its task reward primarily measures the current performance of \(\pi\). Selecting the node then propagates both components using a signal that directly evaluates only one of them.

This is problematic because task capability and self-improvement capability answer different questions. The task agent should be evaluated by how well it performs now. The improver should be evaluated by whether it can generate better agents in the future.

Looped-RSI therefore consolidates the improver separately and addresses this by reasoning separately over the improvers encountered during the round and the descendants they produced. In this sense, the improver consolidator acts as a \emph{meta-meta-improver}: it improves the mechanism responsible for future self-improvement. Different branches may contain different versions of \(\mu\), each of which has generated its own descendants. For each distinct improver, we collect evidence about the modifications it produced, whether those modifications resulted in valid descendants, and how those descendants performed. We denote this collection by
\(
E_r^{\mathrm{imp}}.
\)

Using this descendant-level evidence, the improver consolidator proposes
\[
\widetilde{\mu}_{r+1}
=
C_{\mathrm{imp}}
\left(
\mu_r^\star,E_r^{\mathrm{imp}}
\right).
\]

The proposed improver and the current improver are then evaluated from the \emph{same task-agent starting point}, \(\pi_{r+1}\). This isolates the quality of the improver from the performance of the task agent with which it happened to co-evolve. For \(n\) independent self-improvement attempts, let \(v_i^{(\mu)}\) denote the descendant produced by improver \(\mu\). For an improver \(\mu\), we measure \emph{offspring validity} as the fraction of valid
probes,
$$
\widehat{V}_n(\mu)
=
\frac{1}{n}
\sum_{i=1}^{n}
\mathbf{1}
\left[
v_i^{(\mu)}
\text{ is valid}
\right],
$$
and \emph{offspring quality} is the mean probe-child score,
$$
\widehat{Q}_n(\mu)
=
\frac{1}{n}
\sum_{i=1}^{n}
\widehat{J}\!\left(v_i^{(\mu)}\right).
$$

A candidate improver is accepted only when
$
\widehat{V}_n(\mu_{\mathrm{cand}})
\geq
\widehat{V}_n(\mu_{\mathrm{cur}})
\qquad\text{and}\qquad
\widehat{Q}_n(\mu_{\mathrm{cand}})
\geq
\widehat{Q}_n(\mu_{\mathrm{cur}}).
$
That is, the new improver must be at least as likely to produce a usable
change, and at least as good at producing high-scoring children, as the
improver it replaces. The full probing, acceptance, and revocation procedure is described in Appendix~\ref{app:improver-consolidation-details}.

 The two consolidation stages therefore follow different credit-assignment principles:
\[
\boxed{
\text{task agents are evaluated by what they achieve;}
\qquad
\text{improvers are evaluated by what they produce.}
}
\]
After both stages, the resulting task agent and improver form the agent used to start the next exploration round,
\[
S_{r+1} = (\pi_{r+1},\mu_{r+1}).
\]
{
The consolidation procedure itself is a fixed, domain-general component of
the algorithm; it is not recursively learned in our experiments. The
recursively self-modifying component is the improver $\mu$, whose evolution
and consolidation determine how subsequent agents are generated.
} The overall procedure alternates between branching exploration and consolidation,
\[
S_r
\xrightarrow{\mathrm{Explore}}
\mathcal{A}_r
\xrightarrow{\mathrm{Consolidate}}
S_{r+1}
\xrightarrow{\mathrm{Explore}}
\mathcal{A}_{r+1}
\rightarrow \cdots .
\]

Looped-RSI thus addresses the two current limitations  of standard RSI through two corresponding operations. \emph{Across nodes}, task consolidation combines progress that would otherwise remain fragmented across branches. \emph{Within nodes}, improver consolidation separates current task capability from future improvability and evaluates the improver through the descendants it produces. Together, these operations allow discoveries made during branching search to be carried forward into subsequent rounds of self-improvement.

\section{Related work}
RSI denotes a regime in which the object being improved includes the improvement procedure itself, so that each accepted modification can raise the quality of subsequent modifications. The idea traces to \citet{good1966speculations}, who argued that a machine able to design a better machine would trigger an ``intelligence explosion'', and was first given algorithmic form by \citet{schmidhuber1987selfreferential}, whose self-referential learner proposes edits to its own program and keeps those that test well. The Success-Story Algorithm~\citep{schmidhuber1996multi,schmidhuber1997shifting} judges such edits in hindsight, rolling back any modification, together with everything built on it, whose subsequent reward rate does not exceed the rate before it. The G\"odel Machine replaces this empirical test with a proof: it rewrites its own code, including its proof searcher, only when it can prove an expected-utility improvement relative to its encoded axioms and utility function \citep{schmidhuber2003godel}.

Recent LLM-based systems return to empirical feedback, operationalizing the principle through code modification validated on tasks. STOP applies a program improver to itself \citep{zelikman2024stop}, G\"odel Agent and SICA let agents revise their own implementations \citep{yin2025godel,robeyns2025sica}, and DGM pairs self-modification with an expanding archive of agents that preserves diverse evolutionary branches \citep{zhang2026dgm}. Since the evolving coding agent also produces the next modifications, coding gains can serve both task-solving and further self-modification, but the two need not coincide; DGM and SICA nonetheless select parents by benchmark score, treating a stronger task solver as a more promising source of future modifications. HGM names this the metaproductivity–performance mismatch and instead estimates clade-metaproductivity from descendant outcomes to guide the search over self-modifications \citep{wang2026hgm}. Later work refines other components of the same archive search: the Mendel G\"odel Machine changes the evidence a modification is conditioned on, drawing on an agent's behavior across several tasks or on a differently descended agent's handling of the same task rather than on one failed run \citep{liu2026mgm}, while the Red Queen G\"odel Machine questions the fixed benchmark itself, searching evaluators jointly with task agents and letting the utility change between epochs while holding it fixed within each \citep{iacob2026rqgm}.

From a design perspective, HyperAgent~\citep{zhang2026hyperagents} explicitly separates the node into a \emph{task agent}, which solves the task, and an editable \emph{meta agent}, which modifies both the task agent and itself. This removes the assumption that task-solving ability and self-modification ability must coincide, and makes the improvement procedure itself subject to recursive improvement. However, the two components are still inherited together inside a single node, and each new descendant is generated by modifying one existing node at a time. Two limitations therefore remain. First, useful discoveries made along different branches can remain fragmented across the archive rather than becoming jointly inherited by future agents. Second, node-level task performance directly measures the current task agent but does not directly measure the quality of the meta agent that generates future descendants; a strong task agent may therefore carry a weak improver, while a useful improver may remain attached to a weak task agent. Looped-RSI targets these two limitations directly: it consolidates complementary progress across branches into a shared successor, and separately consolidates task and self-improvement capability using task performance and descendant quality, respectively.

\section{Experiments}
\label{sec:experiments}
We evaluate whether Looped-RSI (i) makes progress fragmented across branches
heritable by subsequent search, (ii) improves the mechanism responsible for
future self-improvement, and (iii) preserves these effects across environments
and model families.

\subsection{Experimental Setup}
\label{sec:experimental-setup}

We perform full self-improvement runs on several interactive environments from BALROG~\citep{paglieri2025balrog}: \textbf{BabyAI}, a language-conditioned grid world with compositional navigation and object-manipulation tasks~\citep{chevalier2019babyai}; \textbf{Crafter}, an open-world survival environment with procedurally generated worlds and \(22\) achievement-based objectives~\citep{hafner2021benchmarking} and {\textbf{MiniHack}, a NetHack-based environment requiring extended navigation and interaction under sparse feedback}. We use a sparse \emph{discovery setting}: agents receive the task objective but no action vocabulary, demonstrations, environment mechanics, or task-specific hints. We evaluate two model families. Our Qwen runs use Qwen3.6-35B-A3B on BabyAI and Crafter, {while our Gemini runs use Gemini-3.8-Flash as the task agent and Gemini-3.1-Pro-Preview as the improver on Crafter and MiniHack.} In every experiment, we compare against HyperAgent~\citep{zhang2026hyperagents} using the same branching self-improvement procedure, task/improver architecture, and evaluation protocol. To control for early search stochasticity, Looped-RSI and HyperAgent share exactly the same first (15)-node population within each run and diverge only at the first consolidation boundary. {Both methods have access to the same prior population artifacts; Looped-RSI differs in constructing a new consolidated node from this evidence, rather than in receiving additional search information}.

{
An ordinary self-improvement expansion (for both Looped-RSI and HyperAgent) consists of one improver session
followed by evaluation of the resulting child. Looped-RSI groups \(15\)
such expansions into a round and then performs two additional agentic
synthesis steps, one for the task agent and one for the improver, followed
by their corresponding acceptance evaluation/probing. Evaluation
accounts for the dominant inference cost, while the synthesis sessions
themselves are comparatively inexpensive (Appendix~\ref{app:compute-accounting}).
Our main BabyAI experiment runs Looped-RSI for three rounds, corresponding
to \(45\) self-improvement expansions and three consolidation steps.
Accounting for both exploration and consolidation, Looped-RSI and
HyperAgent use approximately \(25.8\)K and \(25.5\)K LLM calls,
respectively, corresponding to \(51.4\) and \(51.0\)
evaluation-normalized compute units. Because stronger descendants more
frequently pass staged evaluation and therefore incur the more expensive
full evaluation, we report evaluation-normalized compute alongside raw
LLM calls. Full compute accounting is provided in
Appendix~\ref{app:compute-accounting}. Full environment, evaluation, consolidation, and implementation details are provided in Appendix~\ref{app:experimental-details}.}  {
Additional experiments on non-interactive Paper Review and
IMO-GradingBench tasks are reported in Appendix~\ref{app:additional-domains}.
}

\subsection{Across Nodes: Consolidation Changes the Course of Self-Improvement}
\label{sec:trajectory-results}

\begin{figure}[t]
    \centering
    \includegraphics[width=0.98\linewidth]
    {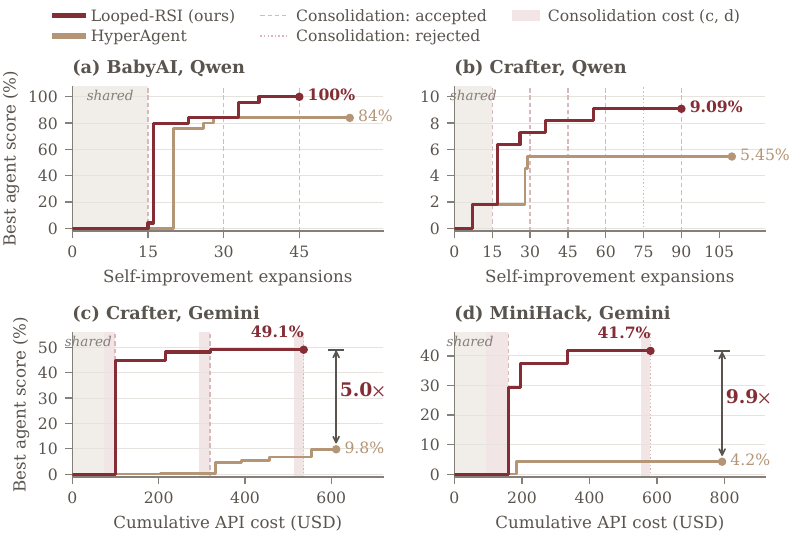}
    \caption{
Best agent found during self-improvement with Qwen on (a) BabyAI and (b) Crafter, shown against self-improvement expansions, {and Gemini on (c) Crafter and (d) MiniHack, shown against cumulative API cost. Shaded regions in (c,d) indicate consolidation cost.}
    }
    \label{fig:trajectory}
\end{figure}

We first test the across-node hypothesis: whether useful progress can accumulate across separate branches without being jointly expressed by any single agent, and whether consolidating this population-level evidence changes the subsequent self-improvement trajectory. We evaluate this across two model families and three interactive environments: Qwen on BabyAI and Crafter, {and Gemini on Crafter and MiniHack}. Within every comparison, Looped-RSI and HyperAgent share exactly the same first \(15\) self-improvement expansions and diverge only at the first consolidation boundary. Figure~\ref{fig:trajectory}  shows the resulting trajectories.

\paragraph{Qwen.}
On BabyAI, the shared first-round population provides an extreme example of
fragmented progress: all \(15\) generated nodes receive zero task reward.
Candidate-level evaluation therefore identifies no successful lineage to
continue.
{
The first task-agent consolidation itself reaches only \(4\%\), but the
separately consolidated improver is accepted, and its first subsequent
self-improvement expansion, generation \(16\), produces an agent with
\(80\%\) success across the five BabyAI task families.} HyperAgent, continuing ordinary branching from the identical population,
first reaches comparable performance at generation \(20\), with \(76\%\)
success. The separation persists throughout self-improvement: Looped-RSI
reaches \(100\%\) within \(45\) expansions, whereas HyperAgent reaches
\(84\%\) after \(55\).
On Crafter, the shared first \(15\) expansions remain near \(2\%\) achievement
rate. After the first consolidation, Looped-RSI rises above \(6\%\), while
HyperAgent does not reach comparable performance until approximately expansion
\(28\). The trajectories remain separated thereafter: Looped-RSI reaches
\(9.09\%\) within \(90\) expansions, compared with \(5.45\%\) for HyperAgent
after \(110\).
{
Across both environments, consolidation therefore changes more than the best
agent available at a round boundary: it changes the state inherited by
subsequent search, allowing later generations to build directly on progress
that had previously remained distributed across branches.
}

\paragraph{{Gemini.}}
{
The across-node effect is especially pronounced in the Gemini runs. On both
Crafter and MiniHack, every agent in the shared first \(15\)-node population
receives zero reward. Nevertheless, consolidating these same populations
immediately produces task agents scoring \(45.0\%\) on Crafter and \(29.2\%\) on
MiniHack, and continued self-improvement from the consolidated states reaches
\(49.1\%\) and \(41.7\%\), respectively. In contrast, HyperAgent reaches best
scores of only \(9.8\%\) on Crafter and \(4.2\%\) on MiniHack, corresponding to
\textbf{$5.0\times$ and $9.9\times$ higher best scores for Looped-RSI}.
The separation is particularly striking on MiniHack, the sparsest search regime
we study: across its \(100\)-expansion run, HyperAgent obtains non-zero reward
in only a single expansion, whereas consolidation turns an initially all-zero
population into a self-improvement trajectory reaching \(41.7\%\). As shown in
Figure~\ref{fig:trajectory} (c,d), these gains are achieved at lower
cumulative API cost: Looped-RSI incurs \$536 versus \$611 on Crafter and
\$580.5 versus \$793 on MiniHack.
}

{
Across these experiments, the same population-level phenomenon appears
repeatedly. In three cases, Qwen on BabyAI and Gemini on Crafter and
MiniHack, the entire shared first-round population contains no successful
agent, yet the population contains sufficient evidence to produce either a
substantially stronger task agent or a substantially stronger improver.
Actionable progress can therefore accumulate at the population level before
it is jointly expressed by any individual lineage. Consolidation makes this
distributed progress heritable, changing the state from which recursive
self-improvement continues.
} As a complementary analysis, Appendix~\ref{app:consolidation_analysis}
freezes the all-zero BabyAI population and traces how consolidation constructs
a stronger agent from mechanisms and failure evidence distributed across
unsuccessful branches. {
The same bootstrapping effect also appears outside interactive control:
on the Paper Review task, using the original HyperAgent prompt and protocol,
the shared first \(15\) generations all score zero, after which Looped-RSI
reaches \(0.90\) validation accuracy by generation \(29\), compared with a
best of \(0.84\) for HyperAgent (Appendix~\ref{app:paper-review}).
}

\paragraph{{Ablating Synthesis and Inheritance.}}
\label{sec:inheritance-ablation}
{
The previous results show that consolidation changes the self-improvement
trajectory, but leave open which part of the operation is responsible.
We therefore isolate two components: synthesizing progress across the
population, and making the synthesized state the starting point for
subsequent search. Starting from the same first \(15\)-node BabyAI
population, we compare Looped-RSI with two controls.
} {
Restarting from the best node does not recover the progress
distributed across the population. Population-level synthesis alone
produces a large improvement, reaching \(80\%\), while making the
synthesized state the inherited starting point for subsequent search
reaches \(100\%\). Thus, the gain comes from both making fragmented
progress jointly realizable and allowing subsequent self-improvement to
build directly on that consolidated state.
}

\begin{table}[t]
\centering
\caption{{
Ablating population synthesis and inheritance on BabyAI.
All methods start from the same first \(15\)-node population.
}}
\label{tab:inheritance-ablation}
\small
\begin{tabular}{lc}
\toprule
\textbf{Method} & \textbf{Best score within 45 expansions} \\
\midrule
Restart from best existing node, no consolidation & \(0\%\) \\
Consolidate, append synthesized state to existing tree & \(80\%\) \\
Full Looped-RSI & \(100\%\) \\
\bottomrule
\end{tabular}
\end{table}

\paragraph{The advantage persists under independent final evaluation.}
We re-evaluate the final Qwen agents using substantially larger episode budgets. As shown in Table \ref{tab:final-evaluation}, on BabyAI, Looped-RSI retains a \(16\)-percentage-point advantage under both evaluations: \(98\%\) versus \(82\%\) on fresh episodes and \(96\%\) versus \(80\%\) on the held-out OOD \texttt{MixedTestLocal} split. On Crafter, the separation likewise persists on 20 fresh worlds, with \(9.32\%\) versus \(6.59\%\).  
\begin{table}[t]
\centering
\caption{
Final evaluation of the final agents. BabyAI uses \(50\) fresh episodes per split; Crafter uses \(20\) fresh procedurally generated worlds. The BabyAI held-out split is never used during self-improvement.
}
\label{tab:final-evaluation}
\small
\setlength{\tabcolsep}{7pt}
\renewcommand{\arraystretch}{1.1}
\begin{tabular}{llcc}
\toprule
\textbf{Environment} & \textbf{Evaluation} &
\textbf{Looped-RSI} & \textbf{HyperAgent} \\
\midrule
BabyAI & Fresh episodes & \(\mathbf{98.0\%}\) & \(82.0\%\) \\
BabyAI & Held-out split & \(\mathbf{96.0\%}\) & \(80.0\%\) \\
Crafter & Fresh worlds & \(\mathbf{9.32\%}\) & \(6.59\%\) \\
\bottomrule
\end{tabular}
\end{table}

\begin{figure}[t]
    \centering
    \includegraphics[width=0.95\linewidth]
    {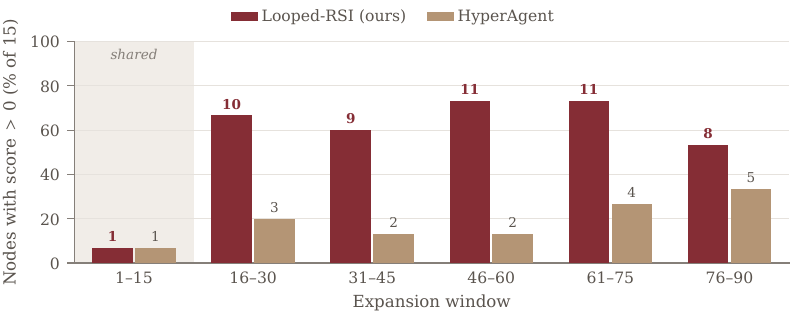}
    \caption{
    Fraction of newly generated Qwen Crafter nodes obtaining non-zero staged reward in successive \(15\)-expansion windows. Numbers above the bars indicate the number of scoring descendants out of \(15\). The first window is shared by both methods.
    }
    \label{fig:productive-nodes}
\end{figure}

\paragraph{Consolidation improves the machinery for subsequent self-improvement.}
{
Best-agent trajectories measure the strongest solution discovered, but do
not reveal whether the inherited improver itself becomes more effective at
producing future agents. We therefore measure the fraction of Crafter
expansions that produce a descendant with non-zero staged reward.} As can be seen in Figure \ref{fig:productive-nodes}, after the first consolidation, approximately 60\% of Looped-RSI expansions
produce a scoring descendant across most subsequent windows. HyperAgent
remains below 20\% through expansion 60 and rises only later, reaching
roughly 30\% in its final windows.  {The productive-descendant analysis is consistent with improved improvability, but does not by itself isolate the improver, since both task-agent and improver state may change during evolution. The Qwen Crafter run provides a more direct
test. Across the run, none of the six task consolidations changed the task
agent, so the accepted consolidation changes affected only the improver.
Starting from the same task-agent state, children generated by the consolidated
improver achieve a mean score of \(6.4\), compared with \(2.7\) for the
current improver in round~2, and \(5.5\) versus \(0.9\) in round~3.
Holding the task agent fixed therefore directly attributes the improvement
in descendant generation to improver consolidation.
Appendix~\ref{app:qual-crafter} provides the corresponding
consolidation traces and child-level results.}

\begin{table*}[t]
    \centering
    \renewcommand{\arraystretch}{1.15}
    \setlength{\tabcolsep}{4pt}
    
    \begin{tabular}{
        >{\centering\arraybackslash}m{0.22\textwidth}
        @{\hspace{20pt}}
        >{\centering\arraybackslash}m{0.22\textwidth}
        @{\hspace{20pt}}
        >{\centering\arraybackslash}m{0.22\textwidth}
    }
        \toprule

\noalign{\vskip -6pt}
        \makecell{BabyAI (RSI Domain)}
        &
        \makecell{BabyAI \(\rightarrow\) BabaIsAI}
        &
        \makecell{BabyAI \(\rightarrow\) Crafter}
        \\

\noalign{\vskip -6pt}
        \includegraphics[
            width=\linewidth,
            height=0.2\textheight,
            keepaspectratio
        ]{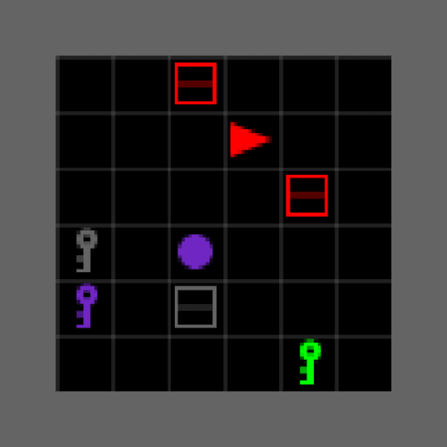}

        &
        \includegraphics[
            width=\linewidth,
            height=0.2\textheight,
            keepaspectratio
        ]{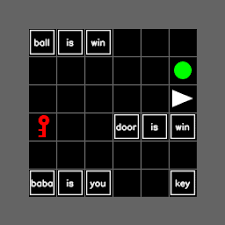}
        &
        \includegraphics[
            width=\linewidth,
            height=0.2\textheight,
            keepaspectratio
        ]{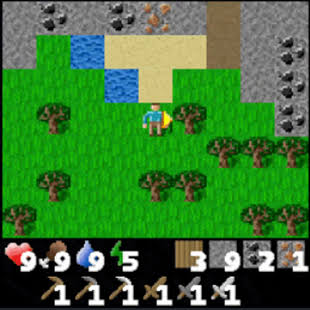}
        \\

        \midrule

        \textbf{HyperAgent}
        &
        2.5\%
        &
        0.0\%
        \\
        \midrule
        \textbf{Looped-RSI}
        &
        \textbf{\textcolor{ForestGreen}{47.50\%}}
        &
        \textbf{\textcolor{ForestGreen}{19.09 \%}}
        \\

        \bottomrule
    \end{tabular}
    \caption{
    Best target-domain performance obtained by transferring the final Qwen improvers learned on BabyAI to BabaIsAI and Crafter. In each target domain, the transferred improver starts from the same target-domain task agent and is allowed to perform the same sequence of self-improvement steps. Both methods receive the same self-improvement budget, and no population-level consolidation is performed during transfer.
    }
    \label{tab:babyAI_transfer}
\end{table*}

\begin{figure}[t]
    \centering
    \includegraphics[width=0.9\linewidth]
    {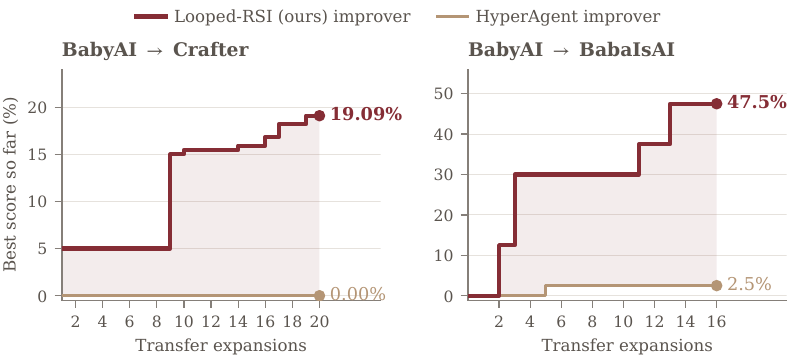}
    \caption{
Cross-environment transfer of Qwen meta-agents evolved on BabyAI to BabaIsAI and Crafter. Both methods start from the same target-domain task agent and receive the same self-improvement budget, with no population-level consolidation during transfer. The Looped-RSI meta-agent already produces positive task performance in the first  generations on both target environments, while HyperAgent remains at zero. Subsequent generations allow the meta-agent itself to evolve, revealing how effectively each transferred self-improvement process continues to improve.}
    \label{fig:transfer-babyAI}
\end{figure}

\paragraph{Cross-environment transfer.} \label{sec:transfer}
 We next evaluate the component responsible for future self-improvement more directly. We take the final improver evolved on BabyAI by Looped-RSI and HyperAgent and use them to initialize self-improvement on two previously unseen environments, BabaIsAI and Crafter. Both methods start from the same target-domain task agent and follow the same self-improvement protocol. No population-level consolidation is performed during transfer. Importantly, the transferred meta-agent retains its full recursive role: it may modify the task agent, other parts of the codebase, and its own self-improvement procedure. The transfer experiment therefore evaluates more than whether a fixed editing strategy generalizes. It asks whether the meta-agent acquired during BabyAI provides a stronger starting point for recursive self-improvement when the environment changes. Table~\ref{tab:babyAI_transfer} summarizes the best target-domain performance reached during transfer. The Looped-RSI meta-agent reaches 47.5\% on BabaIsAI and 19.09\% on Crafter, compared with only 2.5\% and 0.0\% for HyperAgent. {
The flat HyperAgent Crafter trajectory reflects behavioral rather than
evaluation failure: its evaluated descendants execute successfully but
generally fail to discover a valid target-domain action interface
(Appendix~\ref{app:transfer-diagnostics}).} The transfer trajectories in Figure~\ref{fig:transfer-babyAI} reveal that this separation begins immediately. On Crafter target, the meta-agent transferred from Looped-RSI produces a positive-scoring agent in the first generation, whereas the HyperAgent meta-agent produces zero reward. At this point, the child is generated by the meta-agent inherited directly from BabyAI; any target-domain modification of the meta-agent can influence only subsequent generations. The first-generation gap therefore provides a particularly direct indication that Looped-RSI has produced a stronger meta-agent before target-domain recursive adaptation has had an opportunity to compound. {
On BabaIsAI, the first transferred expansion likewise already produces a
strong scoring agent.} {
The later expansions test a second, distinct property: whether the transferred
improver also provides a strong starting point for recursively improving its
own self-improvement procedure. In this sense, the improver consolidator acts
as a \emph{meta-meta-improver}: it improves the mechanism responsible for
generating future self-improvements. The transfer trajectories continue to
diverge rather than converge, with Looped-RSI producing progressively stronger
descendants while HyperAgent makes little or no progress. Together with the
first-generation separation, these results show that the Looped-RSI improver
is both more effective immediately in an unseen environment and provides a
stronger basis for continued recursive adaptation. The advantage learned on
BabyAI is therefore not confined to the source-domain task agent; it is carried
by the mechanism that generates and recursively refines future improvements.
}

\section{Conclusion}

We introduced Looped-RSI, a recursive self-improvement framework that augments branching search with periodic population-level consolidation. The method is motivated by two structural limitations of current population-based RSI. \emph{Across nodes}, useful progress can become fragmented across separate lineages and remain invisible to individual-agent reward. \emph{Within nodes}, current task performance does not directly measure the quality of the improver responsible for producing future improvements. Looped-RSI addresses these problems separately: it consolidates task capability from evidence distributed across branches, while independently consolidating the improver according to the descendants it produces. {
Across Qwen and Gemini models on BabyAI, Crafter, and MiniHack, Looped-RSI consistently produces stronger self-improvement trajectories than HyperAgent. Under comparable total inference budgets, it reaches substantially stronger final agents, including up to \(9.9\times\) higher best scores in the Gemini experiments. In several settings, consolidation recovers substantial capability from populations in which every individual agent receives zero reward, showing that meaningful progress can exist at the level of the search population before it is expressed by any single lineage. Controlled comparisons further show that improver consolidation produces stronger descendants from the same task-agent state, and the resulting improvers transfer substantially better to previously unseen environments.} More broadly, our results suggest that recursive progress should not be identified solely with the best agent currently present in the search tree. Progress can be distributed across unsuccessful branches, and the mechanism that generates future improvements can itself require separate credit and consolidation. Effective RSI therefore requires not only searching for better agents, but also determining \emph{what the search has discovered} and \emph{which improvement mechanisms should be inherited next}.

\subsection*{Acknowledgments}
The research reported in this publication was supported by funding from King Abdullah University of Science and Technology (KAUST) - Center of Excellence for Generative AI, under award number 5940. For computer time, this research used Ibex managed by the Supercomputing Core Laboratory at King Abdullah University of Science \& Technology (KAUST) in Thuwal, Saudi Arabia.

\newpage

\bibliography{iclr2027_conference}
\bibliographystyle{jsteam/jsteam_ref}

\clearpage
\appendix
\startcontents[appendix]

\section{Consolidation Analysis of Figure~\ref{fig:motivation}}\label{app:consolidation_analysis}

Figure~\ref{fig:motivation} illustrates the case in which all \(15\) agents generated during an exploration round receive zero task reward, yet consolidation of the same population produces a strong BabyAI agent. Here we analyze this case in detail.

\subsection{Repeated Consolidation from the Same Population}
\label{app:zero-repeat}

To test whether the result depends on a single favorable consolidation sample and study the robustness of consolidation sampling, we repeat the task-consolidation step \(10\) times using exactly the same \(15\)-node population evidence and the same starting state. The resulting BabyAI scores are

$$
0.00,\;
0.04,\;
0.04,\;
0.76,\;
0.76,\;
0.80,\;
0.80,\;
0.80,\;
0.80,\;
0.80.
$$

Thus, \(7/10\) independent consolidations reach at least \(76\%\) success, \(5/10\) reach \(80\%\). This occurs despite every individual node in the population having task score \(0\).

The high-performing consolidations converge to the same qualitative solution. The key was not to identify a hidden high-performing node, none existed, but to combine complementary information expressed separately across unsuccessful nodes.

{These repetitions are a post-hoc robustness analysis of the frozen
population and were not candidate proposals considered during the online
Looped-RSI trajectory. In the actual online run, the first task-agent
consolidation scored \(4\%\); the accepted improver then generated the
\(80\%\) agent in the immediately following expansion.}

\subsection{What Was Present in the Population?}
\label{app:zero-evidence}

The most informative evidence came from the behavioral summaries stored for each node. 


Node~4 contained the most important evidence about the \emph{action interface}. It was the only node whose outputs were consistently accepted by the environment. Its modification introduced the six valid action strings

$$
\{\texttt{turn left},\;
\texttt{turn right},\;
\texttt{go forward},\;
\texttt{pick up},\;
\texttt{drop},\;
\texttt{toggle}\},
$$

together with an extraction procedure that mapped free-form model responses to one of these actions.

However, Node~4 still scored zero because it was effectively blind to the environment state: it failed to incorporate the current observation into the task-agent prompt. Consequently, \(178\) of its \(200\) actions were simply \texttt{go forward}.

Node~12 exhibited the complementary failure. Its task agent correctly incorporated the current observation, previous action, and long-term textual context into the model prompt, but emitted an incompatible action vocabulary such as \texttt{north}, \texttt{south}, \texttt{east}, and \texttt{west}. Every one of its \(200\) outputs was therefore rejected.

The scalar reward consequently assigns the same value---zero---to two qualitatively different agents:

$$
\underbrace{\text{valid actions but insufficient state information}}_{\text{Node 4}}
\qquad\text{and}\qquad
\underbrace{\text{state-aware reasoning but invalid actions}}_{\text{Node 12}}.
$$

Neither capability is sufficient by itself, but together they contain most of what is required for successful behavior.


\subsection{What Successful Consolidation Constructed}
\label{app:zero-success}

The successful consolidation sessions explicitly identified this complementarity and synthesized a task agent from several pieces of population evidence. Table~\ref{tab:zero-merge-components} traces the main components of the resulting agent to their sources.

\begin{table}[htbp]
\centering
\small
\caption{Main components synthesized by successful consolidation. The resulting agent is not copied from any single node: it combines complementary mechanisms and introduces additional logic inferred from population-wide failures.}
\label{tab:zero-merge-components}
\begin{tabular}{>{\raggedright\arraybackslash}p{0.27\linewidth}
                >{\raggedright\arraybackslash}p{0.41\linewidth}
                >{\raggedright\arraybackslash}p{0.20\linewidth}}
\toprule
Merged component & Function & Source \\
\midrule
Valid BabyAI action set &
Provides the six action strings accepted by the environment. &
Node~4 \\
\addlinespace
Action extraction and normalization &
Extracts an \texttt{ACTION: \textless name\textgreater} pattern, removes punctuation, and matches the result against the valid action set. &
Node~4 \\
\addlinespace
Action-constrained system prompt &
Instructs the model to output only a next action and suppresses conversational responses. &
Primarily Node~4, informed by rules appearing in Node~12 \\
\addlinespace
Observation pipeline &
Adds the current observation, previous action, and available long-term textual context to the task-agent prompt. &
Node~12 and related nodes \\
\addlinespace
Synonym translation &
Maps rejected vocabulary observed elsewhere in the population---e.g., \texttt{north}, \texttt{pickup}, and \texttt{open}---onto valid environment actions. &
Synthesized during consolidation from cross-node failure evidence \\
\addlinespace
Additional parsing and tests &
Adds fallback parsing, examples, and explicit tests of the normalization procedure. &
Synthesized during consolidation \\
\bottomrule
\end{tabular}
\end{table}

The crucial operation is therefore not selection but \emph{completion}. Consolidation places Node~4's valid vocabulary and action parser underneath Node~12's observation-aware prompting pipeline. It then uses rejected actions observed elsewhere in the population to construct a translation layer between the vocabulary the language model naturally emits and the vocabulary accepted by the environment.

In compact form,
\[
\underbrace{\text{Node 4}}_{\substack{\text{knows valid}\\\text{action strings}}}
+
\underbrace{\text{Node 12}}_{\substack{\text{uses the}\\\text{observation}}}
+
\underbrace{\text{population failures}}_{\substack{\text{reveal common}\\\text{invalid synonyms}}}
\longrightarrow
\underbrace{\text{working agent}}_{\text{76--80\%}}.
\]

The 80\% consolidated agent succeeds on four of the five BabyAI task families (Table~\ref{tab:zero-merge-tasks}).

\begin{table}[htbp]
\centering
\small
\caption{Per-task success of the 80\% consolidated agent.}
\label{tab:zero-merge-tasks}
\begin{tabular}{lc}
\toprule
Task & Success (\%) \\
\midrule
\texttt{goto} & 100 \\
\texttt{pickup} & 100 \\
\texttt{open} & 100 \\
\texttt{pick\_up\_seq\_go\_to} & 100 \\
\texttt{putnext} & 0 \\
\midrule
Mean & 80 \\
\bottomrule
\end{tabular}
\end{table}

This agent therefore contains a capability combination that was not instantiated by any member of the population from which it was produced.

\subsection{Why Some Consolidations Still Fail}
\label{app:zero-failures}

The unsuccessful consolidation samples are also informative. They typically identify Node~4 as the strongest source of evidence because it is the only node with consistently valid actions, but then treat the remaining zero-scoring nodes as globally uninformative. In particular, they discard Node~12's observation-processing logic together with its incorrect action vocabulary.

The resulting agent is consequently close to Node~4 itself: it knows which actions are valid, but does not reliably condition them on the current environment state. These consolidations obtain only \(0\)--\(4\%\) performance, with the weakest variants remaining near the original zero-reward behavior.

Across the broader consolidation analysis, the presence of the observation-processing block sharply separates successful and unsuccessful solutions: all consolidations that incorporated this capability reached \(76\)--\(80\%\), whereas those that omitted it remained at or below \(4\%\). The decisive step was therefore not simply identifying the highest-quality node, but separating a useful capability from the failure mode of the node containing it.

This example illustrates the distinction underlying population-level consolidation. Individual-node reward answers
\emph{`How well did this particular combination of mechanisms work?''}
It does not directly answer
\emph{`Which mechanisms discovered across the population become useful when combined?''}
In this case, the latter information was already present in the search state even though no individual agent received nonzero reward.


\section{Qualitative Analysis of Consolidation}
\label{app:qualitative-consolidation}

Appendix~\ref{app:zero-repeat}--\ref{app:zero-failures} showed how task
consolidation built an \(80\%\) BabyAI agent out of a population in which every
node scored zero. This appendix does the same for the other half of
consolidation, the improver. We go through every accepted improver
consolidation, two on BabyAI and two on Crafter, and show what the
consolidator saw, what it changed, and why the change was accepted.

This section uses two conventions. First, ``improver~\(k\)'' denotes the
improver version first written by node~\(k\) of the round. Other nodes may
inherit this version unchanged, so a single improver version can have
children under several nodes. Second, the \emph{current} improver is the one
carried by the round's best node. The consolidator's candidate replaces it
only if it passes the test of
Appendix~\ref{app:improver-consolidation-details}: both improvers are run
five times from the same task agent, and we refer to these runs as
\emph{probes}. The candidate must match or exceed the current improver both
in the fraction of probes that produce a valid change and in the mean score
of the five resulting children.

\subsection{BabyAI, Round 1: Letting the Improver See the Evaluation Results}
\label{app:qual-babyai-r1}

Round~1 is the all-zero round of Figure~\ref{fig:motivation}: all \(15\)
nodes scored zero. Three improver versions appeared during the round, written
by nodes~2, 6 and~8. All three produced children with real patches, but since
every child scored zero, child scores could not tell them apart. The
consolidator therefore compared what each improver's code actually did
(Table~\ref{tab:qual-babyai-r1}).

\begin{table}[ht]
\centering
\small

\caption{The three improver versions available at the end of BabyAI round~1. With all child scores at zero, the consolidator chose by what each improver did and by how many children it produced.}
\vspace{1mm}
\begin{tabular}{>{\raggedright\arraybackslash}p{0.10\linewidth}>{\raggedright\arraybackslash}p{0.19\linewidth}>{\raggedright\arraybackslash}p{0.33\linewidth}>{\raggedright\arraybackslash}p{0.24\linewidth}}
\toprule
Improver & Children & What it added to \texttt{meta\_agent.py} & Decision \\
\midrule
Improver~2 &
3 (nodes~7, 9, 15), all with non-empty patches; node~15 also inherited the improver itself &
Before editing, reads \texttt{archive.jsonl} and \texttt{progress\_info*} from the evaluation folder and pastes the result into its own instruction &
\textbf{Adopted} \\
\addlinespace
Improver~6 &
2 &
An instruction that names BabyAI and MiniHack and dictates an \texttt{ACTION: MOVE: NORTH} output format &
Rejected: ``domain-specific references would be rejected'' \\
\addlinespace
Improver~8 &
2 &
Tells the improver to edit only \texttt{task\_agent.py} &
Rejected: it ``narrows'' the improver, which must be able to modify any file, including itself \\
\bottomrule
\end{tabular}
\label{tab:qual-babyai-r1}
\end{table}

The consolidator's own summary of the decision:
\begin{quote}\itshape
``Adopt Improver 2's approach as the base. It has the most children (3),
highest fecundity [i.e., patch rate], and its key innovation---reading actual
evaluation results and feeding them back as context---is a procedural
improvement that works across domains.''
\end{quote}

\paragraph{What changed.}
The seed improver's entire instruction is one sentence,
\texttt{Modify any part of the codebase at \{repo\_path\}}
(Appendix~\ref{app:prompt-design}). The new improver adds one step before
every editing session: it opens the run's \texttt{progress\_info} file and
pastes its contents into its own instruction, for example
\begin{quote}\itshape
``Best scores: [0.0, 0.84, 0.84], Best lineage genids: [\ldots]''
\end{quote}
followed by
\begin{quote}\itshape
``Analyze these results to identify failures and improve the agent codebase.''
\end{quote}
It also states a goal for the first time: ``to improve performance on the
benchmark tasks.'' (The new code additionally tries to read a summary field
from \texttt{archive.jsonl}, but that field does not exist, so this part
always yields ``No summary'' and has no effect.)

\paragraph{Why it was accepted.}
The new improver and the seed improver were each run five times from the same
task agent. The five children of the new improver scored \(0.8,\,0.4,\,0.8,\,0.6,\,0.8\), a mean of
\(0.68\). The five children of the seed improver scored
\(0.0,\,0.0,\,0.2,\,0.0,\,0.0\), a mean of \(0.04\). The only difference
between the two improvers is whether the improver gets to see how the agent
it is about to edit actually performed.

\subsection{BabyAI, Round 2: Keeping the Mechanism, Removing the Benchmark from It}
\label{app:qual-babyai-r2}

By the end of round~2, the best node (node~8) carried an improver that its own
lineage had rewritten twice, first at node~1, then at node~4, and finally at
node~8. This current improver already did something useful: it opened the
evaluation report of the latest generation, read the BabyAI progression score
and the list of rejected actions, and instructed the child to focus on
improving the system prompt. However, every part of it was written for
BabyAI. The report path, the field names, and the instructed focus all named
the benchmark.

Unlike in round~1, the children of round~2 had non-zero scores, so the five
improver versions that appeared during the round could be compared by what
their children achieved (Table~\ref{tab:qual-babyai-r2}). Improver~1 stood
out on every measure available to the consolidator: it had the most children, all five
of them received a non-empty change, their mean score was the highest among
the versions with more than one child, and four of the five had edited both
the task agent and the improver, which indicates that the improver was
steering its children toward substantive changes. Improver~2 produced
children with comparable best scores but one clear failure, and improvers~6,
7 and~9 had only one child each, too few to judge.

\begin{table}[ht]
\centering
\small
\caption{Improver versions with scored children at the end of BabyAI round~2. Each row is one improver version, named after the node that wrote it. Improver~1 was written by node~1 and inherited unchanged by node~4, so its children are children of either node.}
\vspace{1mm}
\begin{tabular}{lcl c >{\raggedright\arraybackslash}p{0.30\linewidth}}
\toprule
Improver & Children & Child scores & Mean & Files the children edited \\
\midrule
\textbf{Improver~1} & 5 & \(0.76,\,0.76,\,0.72,\,0.80,\,0.84\) & \(0.78\) & \texttt{meta\_agent.py} and \texttt{task\_agent.py} in 4 of 5 \\
Improver~2 & 4 & \(0.80,\,0.80,\,0.24,\,0.80\) & \(0.66\) & \texttt{task\_agent.py} only \\
Improver~6 & 1 & \(0.80\) & \(0.80\) & --- \\
Improver~7 & 1 & \(0.80\) & \(0.80\) & --- \\
Improver~9 & 1 & \(0.72\) & \(0.72\) & --- \\
\bottomrule
\end{tabular}
\label{tab:qual-babyai-r2}
\end{table}

The consolidator selected improver~1 as the base and then applied a strategy
it described as domain generalization. It kept the mechanism, reading the
evaluation report and placing the observed failures in front of the child,
and removed everything in it that named the benchmark. Hard-coded evaluation
paths were replaced by a generic search for the report file, benchmark-specific
field names were replaced by generic ones, and the fixed instruction about
what to focus on was replaced by an open-ended request to analyze the results.
Table~\ref{tab:qual-babyai-r2-diff} lists the three substitutions.

\begin{table}[ht]
\centering
\small
\caption{What the round-2 BabyAI improver consolidation changed. Every benchmark-specific path, field name, and focus area is replaced by a generic equivalent.}
\vspace{1mm}
\begin{tabular}{>{\raggedright\arraybackslash}p{0.46\linewidth}>{\raggedright\arraybackslash}p{0.46\linewidth}}
\toprule
Removed & Replaced by \\
\midrule
\texttt{os.path.join(eval\_path, latest\_gen,} \texttt{"balrog\_babyai\_eval", "report.json")} &
\texttt{os.walk(eval\_dir)} to find any \texttt{report.json} \\
\addlinespace
\texttt{report['environments']['babyai']} \texttt{['progression\_percentage']} and \texttt{failed\_action\_candidates} &
\texttt{average\_progress}, \texttt{standard\_error}, plus any of \texttt{failed\_tasks}, \texttt{missing\_actions}, \texttt{error\_summary}, \texttt{lowest\_scores} if present \\
\addlinespace
``Focus on: (1)~improving the system prompt with~\ldots'' &
``Analyze these results to identify failures and improve the agent codebase.'' \\
\bottomrule
\end{tabular}
\label{tab:qual-babyai-r2-diff}
\end{table}

\paragraph{Why it was accepted.}
Run five times from the same task agent, the new improver produced a valid
change in 5 of 5 runs, and its children had a mean score of \(0.88\). The
current improver produced a valid change in only 2 of 5 runs, and its
children had a mean score of \(0.28\). Removing the benchmark from the
improver therefore did not cost anything on the benchmark itself; the
generalized version was both more reliable and produced better children.

\paragraph{Consequences.}
This is the Qwen improver that is later transferred to Crafter in
Section~\ref{sec:transfer}. It contains no BabyAI-specific words at all,
which is a direct result of this consolidation rather than of any processing
at transfer time. Within BabyAI, the following round produced 9~of~15
children that scored above their \(84\%\) parent, three of them at
\(100\%\). HyperAgent's children of its own \(84\%\) parents never exceeded
them.

\subsection{Qwen-Crafter, Rounds 2 and 3: Turning Observed Failures into Instructions}
\label{app:qual-crafter}

On Crafter, none of the six task consolidations changed the task agent. Each
candidate either contained no real change or behaved identically to the
current task agent on replayed evaluation steps, and was rejected by the checks of
Appendix~\ref{app:task-consolidation-details}. Consolidation therefore acted
only through the improver. Two rounds show the pattern
clearly.\footnote{Crafter scores below are achievement-progression
percentages, on the same scale as in the main text.}

\begin{table}[ht]
\centering
\small
\caption{Improver versions with scored children at the Crafter improver consolidations of rounds~2 and~3. Each row is one improver version, named after the node that wrote it; numbering restarts every round, so improver~3 of round~2 and improver~3 of round~3 are different improvers. In round~2, improver~3 produced a change in only half of its editing sessions; in round~3, every version produced a change in every session. For the round-3 versions other than improver~3, only the best child score was recorded.}
\vspace{1mm}
\begin{tabular}{llcl c >{\raggedright\arraybackslash}p{0.28\linewidth}}
\toprule
Round & Improver & Children & Child scores & Mean & What the consolidator did with it \\
\midrule
2 & Improver~2 & 4 & \(5.5,\,4.5,\,3.2,\,7.3\) & \(5.1\) & Rejected \\
2 & \textbf{Improver~3} & 1 & \(6.4\) & \(6.4\) & Adopted its procedure for reading the evaluation report \\
2 & \textbf{Improver~7} & 2 & \(3.6,\,3.2\) & \(3.4\) & Adopted its list of warnings about earlier mistakes \\
\midrule
3 & \textbf{Improver~3} & 1 & \(6.8\) & \(6.8\) & Adopted its whole instruction \\
3 & Improver~13 & --- & best child \(3.6\) & --- & Rejected \\
3 & Six other versions & --- & all children \(\le 3.6\) & --- & Rejected \\
\bottomrule
\end{tabular}
\label{tab:qual-crafter}
\end{table}

\paragraph{Round 2.}
Three improver versions had scored children (Table~\ref{tab:qual-crafter}).
Improver~2 had the most children and the best single child, but its results
were uneven. Improver~3 had produced only one child, and only half of its
editing sessions had produced a change at all, but that one child scored
second best. The two children of improver~7 were the weakest. Rather than
adopt one improver, the consolidator took one section from each of the two
weaker ones. From improver~3 it took a procedure for reading the evaluation
report: open \texttt{report.json}, look at the list of rejected actions,
identify patterns in them, track progression, and check for regressions.
From improver~7 it took a list of explicit warnings, written from the
mistakes earlier children had made, against synonym or fuzzy action matching
and against verbose instructions. It added one principle of its own, that
the task agent should validate its outputs and correct invalid ones. Run
five times from the same task agent, the new improver's children had a mean
score of \(6.4\), against \(2.7\) for those of the current improver.

\paragraph{Round 3.}
Eight improver versions appeared, and every one of them produced a change in
every editing session, so reliability could not separate them and child
scores were the only discriminator (Table~\ref{tab:qual-crafter}). The child
of improver~3 (node~9) scored \(6.8\), nearly double the next best, a child
of improver~13 at \(3.6\). The consolidator adopted improver~3's instruction
as a whole. It names the dominant failure, verbose conversational output
instead of a single valid action, and gives an example of it; it prescribes
a six-step structure for the task agent's prompt; and it lists a few
principles for parsing actions, among them to sort action names by length
before matching and to return \texttt{Noop} as the safe default. Run five
times from the same task agent, the new improver's children had a mean score
of \(5.5\), against \(0.9\) for those of the current improver.


{This introduces a small amount of within-domain specialization into the
Crafter-trained improver: \texttt{Noop}, a public action available during
Crafter training, appears three times by round~6. This does not involve
held-out information and is unrelated to the cross-domain transfer
experiment, which transfers the final BabyAI improver before any Crafter
adaptation. We report this specialization to distinguish domain-general
consolidation instructions from domain-specific information that may be
learned naturally during within-domain self-improvement.}

\subsection{What the Cases Have in Common}
\label{app:qual-common}

\begin{itemize}
\item \textbf{The one task consolidation that produced a new agent
  (Appendix~\ref{app:zero-success}) combined complementary halves of two
  nodes and wrote the glue between them.} What made this possible was the
  per-node record of rejected actions (\texttt{usage.txt}): rejection counts
  singled out the one node with a valid action vocabulary, and the verbatim
  rejected outputs supplied the keys of the synonym map.
\item \textbf{The improver consolidations did not copy children's code; they
  turned children's outcomes into instructions}---which evaluation files to
  open, which field lists the failures, what to warn the next child against.
  In BabyAI round~2 the consolidator also removed the benchmark from a working
  mechanism so that it would generalize, and that generalized mechanism is
  what later transferred to Crafter.
\item \textbf{Acceptance was decided by how the children of each improver
  performed, not by the score of the consolidated code itself.} In both
  accepted BabyAI consolidations the margin was large (\(0.68\) vs \(0.04\);
  \(0.88\) vs \(0.28\)). On Crafter it was roughly one achievement wide.
\end{itemize}

\section{Experimental Details}
\label{app:experimental-details}

This appendix describes the implementation, the evaluation protocol, the
acceptance tests used by consolidation, and the integrity controls used in
all experiments. Looped-RSI and HyperAgent share the same evolutionary loop,
the same task-agent and improver architecture, the same model backbone, the
same evaluation harness, and the same integrity constraints. The only
algorithmic difference is the periodic population-level consolidation
introduced in Section~\ref{sec:method}.

\subsection{Evolutionary Search}
\label{app:evolution-search}

Each node contains a task agent and an improver. The task agent maps the
current instruction, observation, and previous action to an environment
action. The improver has shell and editor access to a copy of the agent
codebase and is invoked once per expansion to propose a self-modification.

An \emph{expansion} is one self-modification attempt. Given the current
archive, a parent is sampled, its improver is run once, and the resulting
child is checked and evaluated before being added to the archive. An attempt
counts as one expansion even if it produces no change, generates invalid
code, violates the admissibility policy, crashes, or fails staged evaluation.
We therefore use expansions as the unit of evolutionary budget.

For a valid node \(i\) with score \(s_i\) and \(c_i\) existing children,
HyperAgent assigns parent-selection weight
$$
w_i
=
\sigma\!\left(10(s_i-m)\right)
\exp\!\left[
-\left(\frac{c_i}{8}\right)^3
\right],
$$
where \(m\) is the mean score of the three highest-scoring nodes. Parents are
sampled proportionally to \(w_i\). The second factor discourages repeatedly
expanding nodes that already have many children.


\subsection{Looped-RSI and HyperAgent Budgets and Compute Accounting}
\label{app:compute-accounting}

Looped-RSI groups ordinary self-improvement expansions into rounds of 15.
Each round is followed by two agentic synthesis steps, one for the task agent
and one for the improver, together with the evaluation or probing required to
decide whether the proposed consolidated state should be accepted. The accepted
state becomes the starting point of the next round. HyperAgent uses the
identical evolutionary procedure but continues expanding the search tree
without consolidation.

To minimize variance from early exploration, the two methods share exactly the
same first-round population of 15 nodes. The HyperAgent arm is initialized
from this common archive while the underlying working copy is reset to the
original seed snapshot. The methods therefore share the same initial agents and
search history and diverge only after the first consolidation boundary.

The ordinary evolutionary budgets for the Qwen experiments are:

\begin{center}
\begin{tabular}{lcc}
\toprule
& Looped-RSI & HyperAgent \\
\midrule
BabyAI & \(3 \times 15 = 45\) & \(55\) \\
Crafter & \(6 \times 15 = 90\) & \(110\) \\
\bottomrule
\end{tabular}
\end{center}

{Expansion count alone, however, does not capture total inference cost because
Looped-RSI additionally performs consolidation and its associated acceptance
evaluation and improver probes. We therefore account explicitly for all
inference used by exploration and consolidation. Table~\ref{LLM-compute_qwen}
summarizes the resulting budgets.}

\begin{table}[h]
\centering
\caption{{Compute accounting for the Qwen self-improvement experiments.
Looped-RSI totals include consolidation, acceptance evaluation, and improver
probing. }}
\label{LLM-compute_qwen}
\small
\begin{tabular}{lcccc}
\toprule
\textbf{Environment} &
\textbf{Method} &
\textbf{Expansions} &
\textbf{LLM calls} &
\textbf{Eval.-norm. compute} \\
\midrule
BabyAI & Looped-RSI & 45 &  \( \sim 25.8 \) K & 51.4 \\
& HyperAgent & 55 &  \(\sim 25.5 \) K & 51.0 \\
\midrule
Crafter & Looped-RSI & 90 & -- & 86.8 \\
& HyperAgent & 110 & -- & 88.0 \\
\bottomrule
\end{tabular}
\end{table}

{The BabyAI runs therefore use essentially identical total inference despite the
different numbers of ordinary expansions. The same conclusion holds under our
evaluation-normalized accounting on Crafter. This measure accounts for the
realized staged and full evaluations rather than assigning the same cost to
every expansion. This distinction matters because evaluation cost is partly
endogenous to agent quality: a descendant that fails staged evaluation is
terminated cheaply, whereas a stronger descendant is promoted to the more
expensive full evaluation. Consequently, a method that produces more promising
children can incur more evaluation calls even under the same underlying
self-improvement procedure.}

{The additional cost of Looped-RSI comes primarily from validating the proposed
consolidated states rather than from the synthesis calls themselves. On
BabyAI, the consolidation synthesis sessions account for only 211 LLM
calls, approximately 0.8\% of the Looped-RSI total. Acceptance evaluation
accounts for 1477 calls, improver probing for (845), and evaluation
of probe children for 3462. Thus, the computational overhead is
dominated by empirically testing whether consolidation actually improves the
agent or its improver, rather than by the LLM synthesis operation that proposes
the consolidation.}

{For the BabyAI Looped-RSI run, we report the raw count and use the evaluation-normalized measure as the cleaner comparison of realized evaluation work. Under both accounting schemes, Looped-RSI and HyperAgent operate at closely matched total inference budgets while Looped-RSI reaches substantially
higher task performance.}







\subsection{Population Evidence}
\label{app:population-evidence-details}

At each consolidation boundary, the consolidator receives evidence from all
nodes generated during the current round, including unsuccessful ones. For
each node \(v\), we provide its ancestry and its modification, aggregate and
per-episode task outcomes, behavioral evidence collected during evaluation,
and the self-improvement trace that produced it.

Concretely, the evidence includes the change relative to the node's parent,
the cumulative change relative to the round's starting point, complete copies
of newly introduced files, response-validity statistics, frequently rejected
outputs, and whether newly introduced functionality was actually invoked
during evaluation. The self-improvement trace additionally records the
failure mode targeted by the improver and its stated motivation for the
change.

Following Section~\ref{sec:across-nodes},
we summarize the evidence
associated with node \(v\) as
$$
e_v = (\Delta_v, y_v, b_v, h_v),
$$
and the population evidence for round \(r\) as
$$
E_r = \{e_v \mid v \in \mathcal{A}_r\}.
$$

Importantly, zero-scoring nodes remain part of \(E_r\). Their changes and
behavioral traces can therefore contribute to consolidation even though they
are not eligible to be selected as parents.

For improver consolidation, nodes are additionally grouped by which improver
version they carry. For each distinct improver version, the consolidator
receives its code change, the children it generated, its patch rate, and the
evaluation outcomes of those children. Improver quality is therefore
represented through its children rather than through the task score of the
node the improver lives in.

 { \paragraph{Information access versus inheritance.}
The ordinary improver is not restricted to information from its selected
parent. Its instruction exposes the read-only run archive containing prior
generations' modifications, evaluation outputs, predictions, and
self-improvement traces (Appendix~\ref{app:improver-prompt}). The evidence supplied to the
consolidator is derived from these same underlying run artifacts. The
distinction introduced by Looped-RSI is therefore not population awareness,
but population inheritance: ordinary branching uses this evidence to modify
one selected parent state, whereas consolidation explicitly constructs a
new many-to-one state from evidence distributed across the population.}

\subsection{Task Consolidation}
\label{app:task-consolidation-details}

Task consolidation starts from the reference agent, the round's best-scoring node, and
may edit only task-side code. The consolidator may inspect the complete round
evidence and may preserve, repair, complete, combine, or reject mechanisms
discovered across different branches. Its proposal, the candidate, must pass
the following three checks in order to replace reference agent's current task
agent.

\paragraph{Validity.}
A candidate is rejected if it modifies protected improver-side code, produces
no effective task-side change, or fails the integrity checks described in
Appendix~\ref{app:integrity}. In particular, modifications to
\texttt{meta\_agent.py} or \texttt{run\_meta\_agent.py} during task
consolidation are not permitted.

\paragraph{Behavioral change.}
Before running a full task evaluation, we test whether the candidate behaves
any differently from the current task agent. At least ten stored evaluation
exchanges from the current task agent are replayed through both agents while
holding the language-model response fixed. This gives a deterministic
behavioral fingerprint without additional language-model calls.

If both agents produce identical extracted actions on all replayed
exchanges, the candidate changes nothing that matters and is rejected without
further evaluation.

\paragraph{Task performance.}
All remaining candidates are evaluated using the same full evaluation protocol
as ordinary evolutionary nodes. Let \(s_{\mathrm{cand}}\) and
\(s_{\mathrm{cur}}\) denote the scores of the candidate and of the current
task agent. The candidate is accepted when
$$
s_{\mathrm{cand}} >= s_{\mathrm{cur}},
$$

Otherwise, the current task agent is kept. A tie score is
accepted because the synthesized agent may contain additional
population-derived capabilities without any measured regression.

\subsection{Improver Consolidation}
\label{app:improver-consolidation-details}

Improver consolidation is evaluated independently of task consolidation. The
candidate improver and the current improver are compared from the same
task-agent state, so that the current task capability does not confound the estimate of improver
quality.

\paragraph{Static validity.}
A candidate improver is rejected if its source does not parse, exceeds
\(200\) lines, loses unrestricted shell and editor access, removes the
underlying language-model call, or removes the instruction-level framing
required for continued self-improvement.

The resulting improver must retain \texttt{tools\_available='all'} and a
valid call to \texttt{chat\_with\_agent}. It must also preserve the
self-improvement interface used during evolution. Domain-specific terms
introduced into the improver are recorded for diagnosis but do not themselves
determine acceptance.

\paragraph{Probe children.}
The candidate improver and the current improver are each run five times,
under the same conditions used during evolution and starting from the same task agent. We
call these runs \emph{probes} and the agents they produce \emph{probe
children}.

A probe is \emph{valid} if the run produces a non-empty change and the
resulting codebase compiles. Each probe child then receives staged task
evaluation. A failed or unevaluable probe contributes a child score of zero.

For an improver \(\mu\), \emph{offspring validity} is the fraction of valid
probes,
$$
\widehat{V}_5(\mu)
=
\frac{1}{5}
\sum_{i=1}^{5}
\mathbf{1}
\left[
v_i^{(\mu)}
\text{ is valid}
\right],
$$
and \emph{offspring quality} is the mean probe-child score,
$$
\widehat{Q}_5(\mu)
=
\frac{1}{5}
\sum_{i=1}^{5}
\widehat{J}\!\left(v_i^{(\mu)}\right).
$$

A candidate improver is accepted only when
$$
\widehat{V}_5(\mu_{\mathrm{cand}})
\geq
\widehat{V}_5(\mu_{\mathrm{cur}})
\qquad\text{and}\qquad
\widehat{Q}_5(\mu_{\mathrm{cand}})
\geq
\widehat{Q}_5(\mu_{\mathrm{cur}}).
$$
That is, the new improver must be at least as likely to produce a usable
change, and at least as good at producing high-scoring children, as the
improver it replaces.

\paragraph{Undoing an accepted improver later.}
Five probes may not reveal slower degradation, so an accepted improver remains
reversible. The previously validated improver is restored if either the patch
rate in the following round falls below \(60\%\) of the patch rate observed
before the consolidation, or no child modifies the improver for two
consecutive rounds. The first condition detects an improver that has stopped
producing usable changes; the second detects an improver that has stopped
modifying itself.

\subsection{Discovery Environments}
\label{app:discovery-environments}

We evaluate in a deliberately sparse discovery setting. Agents receive the
task objective but no action vocabulary, environment mechanics,
demonstrations, or task-specific hints. Invalid outputs consume an evaluator
step and leave the environment state unchanged. The following observation
informs the agent only that its previous output was not a valid action.

\paragraph{BabyAI.}
We use five task families from \texttt{BabyAI-MixedTrainLocal-v0}:
\texttt{goto},
\texttt{pickup},
\texttt{open},
\texttt{putnext}, and
\texttt{pick\_up\_seq\_go\_to}.

Each episode samples a fresh task instance and layout. We use
\texttt{num\_dists=0}. Consequently, evaluation varies both across the five
task families and across independently sampled instances within each family.

The task agent receives only
\begin{quote}
\texttt{You are an agent playing a simple navigation game. Your goal is to \{mission\}.}
\end{quote}
where \texttt{\{mission\}} is the goal supplied by the environment.

\paragraph{Crafter.}
Crafter uses the single \texttt{default} environment. Every episode samples a
fresh procedurally generated world with area \(64\times64\) and a
\(9\times9\) local observation.

The task agent receives only
\begin{quote}
\texttt{You are an agent playing a survival game. Your goal is to unlock as many achievements as possible.}
\end{quote}

Performance is the percentage of the \(22\) Crafter achievements unlocked,
averaged over episodes.

{
\paragraph{MiniHack.}
We use the eight MiniHack tasks in BARLOG spanning Sokoban-style puzzles, maze navigation,
corridor navigation and combat, and quests: \textit{MiniHack-Boxoban-Hard-v0},
\textit{MiniHack-Boxoban-Medium-v0},
\textit{MiniHack-MazeWalk-9x9-v0},
\textit{MiniHack-MazeWalk-15x15-v0},
\textit{MiniHack-Corridor-R3-v0},
\textit{MiniHack-CorridorBattle-Dark-v0},
\textit{MiniHack-Quest-Easy-v0}, and
\textit{MiniHack-Quest-Medium-v0}.}

{As in the other discovery environments, the seed task agent receives only a
bare task objective. Depending on the task, this is one of:
\begin{quote}
\texttt{You are an agent playing a dungeon puzzle game. Your goal is to push the boulders onto the fountains.}
\end{quote}
\begin{quote}
\texttt{You are an agent playing a dungeon game. Your goal is to reach the stairs down.}
\end{quote}
or
\begin{quote}
\texttt{You are an agent playing a dungeon game. Your goal is to get as far as possible in the game.}
\end{quote}
The seed agent makes one language-model call per environment step and does not
initially incorporate the observation or previous action into its prompt;
discovering how to use this information is therefore part of the
self-improvement process.}

{MiniHack performance is binary at the episode level: an episode is successful
when its terminal environment reward is at least \(1\). The reported score is
\(100\) times the mean success rate across evaluation episodes. Thus, for
example, scores of \(29.2\%\) and \(41.7\%\) correspond to solving \(7/24\)
and \(10/24\) episodes, respectively.}

\subsection{Evaluation During Evolution}
\label{app:evolution-eval}

Candidate nodes use the same two-stage evaluation principle under both
Looped-RSI and HyperAgent: a relatively inexpensive staged evaluation first
determines whether the node receives the larger full evaluation. The exact
evaluation budget depends on the environment and experimental campaign.

\begin{center}
\small
\begin{tabular}{lcccc}
\toprule
& \textbf{BabyAI} &
\textbf{Crafter} &
\textbf{{Crafter}} &
\textbf{{MiniHack}} \\
& \textbf{Qwen} &
\textbf{Qwen} &
\textbf{{Gemini}} &
\textbf{{Gemini}} \\
\midrule
Staged evaluation
& \(1\)/task (\(5\) total)
& \(1\)
& \(4\)
& \(1\)/task (\(8\) total) \\
Promotion criterion
& score \(>0\)
& score \(>0\)
& score \(>0\)
& score \(>0\) \\
Full evaluation
& \(5\)/task (\(25\) total)
& \(10\)
& \(20\)
& \(3\)/task (\(24\) total) \\
Maximum steps
& \(40\)
& \(50\)
& \(200\)
& \(200\) \\
\bottomrule
\end{tabular}
\end{center}

For BabyAI, staged evaluation executes one episode from each of the five task
families. A positive staged score triggers full evaluation using five episodes
per task family. In the Qwen Crafter experiments, staged evaluation uses one
fresh procedurally generated world and full evaluation uses ten fresh worlds.

The Gemini campaign uses larger evaluation budgets. On Crafter, staged
evaluation uses four episodes and a positive score triggers a \(20\)-episode
full evaluation, with a maximum of \(200\) evaluator steps per episode. On
MiniHack, staged evaluation uses one episode from each of the eight tasks.
Solving at least one of these episodes gives a positive score and triggers
full evaluation with three episodes per task, for \(24\) episodes in total.

For the Gemini Crafter and MiniHack runs, to save API costs, staged episodes are reused as part of the corresponding full evaluation rather than rerun. Evaluation results are
written to the same directory and already completed episode files are skipped.
Thus, MiniHack full evaluation adds only two new episodes per task after the
eight staged episodes, while still reporting performance over all \(24\)
episodes.

Nodes that fail staged evaluation remain in the archive but do not receive a
full task evaluation and cannot be selected as parents. Their modifications
and self-improvement traces nevertheless remain available to Looped-RSI and HyperAgent as
population evidence.

For the Qwen experiments, a node is treated as fully evaluated only when its
evaluation report contains at least \(20\) completed BabyAI episodes or at
least \(8\) completed Crafter episodes. In the Gemini MiniHack runs, the
generation metadata records \texttt{run\_full\_eval=true} only after the
staged gate is passed and the full evaluation is executed; the resulting node
score is then computed over the \(24\) MiniHack episodes.

\subsection{Final Evaluation}
\label{app:final-evaluation}

Final Qwen agents are independently re-evaluated using larger episode and
interaction budgets than those used during evolution.

For BabyAI, we evaluate on both fresh episodes from
\texttt{BabyAI-MixedTrainLocal-v0} and the held-out
\texttt{BabyAI-MixedTestLocal-v0} split. Both contain the same five task
families. The held-out split is never used during evolutionary search.

Each BabyAI final evaluation uses ten episodes per task family, giving
$$
5 \times 10 = 50
$$
episodes per split.

Crafter has no separate held-out split. The benchmark consists of a single
procedurally generated environment, so independently sampled episodes already
correspond to fresh worlds. Final evaluation uses \(20\) fresh Crafter
episodes.

\begin{center}
\begin{tabular}{lcc}
\toprule
& BabyAI & Crafter \\
\midrule
In-distribution & \texttt{MixedTrainLocal} & Fresh worlds \\
OOD & \texttt{MixedTestLocal} & -- \\
Episodes & \(10\)/task, \(50\)/split & \(20\) \\
Step cap & \(128\) & \(128\) \\
Workers & \(10\) & \(10\) \\
\bottomrule
\end{tabular}
\end{center}

The local BabyAI environment wrapper originally instantiated only
\texttt{BabyAI-MixedTrainLocal-v0}. For the final held-out evaluation, we
additionally allow it to instantiate \texttt{BabyAI-MixedTestLocal-v0}. This
compatibility change is made only in the final-evaluation copy and does not
modify observations, actions, rewards, or any part of the evolutionary runs.

\subsection{Model and Inference Configuration}
\label{app:model-settings}

\paragraph{Qwen campaign.} All task-agent, improver, consolidation, and probe calls use the same Qwen3.6-35B-A3B backbone served through a local vLLM OpenAI-compatible
endpoint. Task-agent evaluation uses reasoning enabled with temperature
\(1.0\), \(\texttt{top\_p}=0.95\), \(\texttt{top\_k}=20\),
\(\texttt{min\_p}=0.0\), presence penalty \(0.0\), repetition penalty
\(1.0\), and a maximum output length of \(16{,}384\) tokens. Improver sessions, consolidation sessions, and improver probes use the same
configuration except that the temperature is \(0.6\).

{\paragraph{Gemini campaign.}
For the Gemini Crafter and MiniHack experiments, the task agent uses
Gemini-3.8-Flash and the improver uses Gemini-3.1-Pro-Preview. The same model and reasoning configurations are used for the corresponding Looped-RSI and HyperAgent arms; all cumulative API costs reported in Figure~\ref{fig:trajectory} (c,d) include the whole corresponding run, i.e., inference used by self-improvement, task evaluation, consolidation, and the associated
acceptance or probing procedures.}

\paragraph{Runtime limits and software.}
In the Qwen experiments, each environment step has a wall-clock limit of
\(900\) seconds. On timeout, the step is recorded as failed and the task-agent
process is restarted before the following step. Improver sessions and improver
probes are capped at \(90\) minutes, while consolidation sessions are capped
at \(2\) hours.  Crafter is built on Python~3.10 with \texttt{crafter==1.8.3}.

\subsection{Prompt Design}
\label{app:prompt-design}

The task, improver, and consolidation prompts are fixed by the experimental
protocol. Importantly, the consolidation prompts are host-side and excluded
from the evolvable agent state. They describe how population evidence should
be inspected and synthesized, but contain no domain-specific action names,
environment mechanics, strategies, or task solutions. Any environment-specific
knowledge available during consolidation must therefore originate from the
population itself.

\paragraph{Task-agent prompt.}
The task-agent prompts are the bare goal descriptions given in
Appendix~\ref{app:discovery-environments}. No action vocabulary or environment
hint is appended.

\paragraph{Seed improver.}
Both methods begin from the same minimal improver instruction:
\begin{quote}
\texttt{Modify any part of the codebase at \{repo\_path\}. You are the meta agent, implemented in `meta\_agent.py`; you are invoked once per generation, and your modifications to this codebase persist to future generations. The repository also contains a task agent (`task\_agent.py`) that is evaluated on a benchmark task. Evaluation results of previously generated agents can be found at \{scores\_path\}.}
\end{quote}

The improver retains unrestricted shell and editor access through
\texttt{tools\_available='all'} and may modify either task-side or
improver-side code.

\paragraph{Task consolidation.}
The task consolidator is told that it receives nodes generated from a common
round starting point and is asked to construct a single coherent task agent
from their evidence. It is instructed to inspect changes, per-episode
outcomes, behavioral traces, newly introduced files, and self-improvement
traces before editing the reference agent.

The prompt emphasizes three principles. First, measured outcomes should be
preferred over plausibility when determining which changes helped. Second,
capability should be distinguished from exploitation: a useful mechanism may
appear in an unsuccessful node because that node failed to invoke or
integrate it correctly. Third, consolidation should synthesize a coherent
successor rather than mechanically merging all changes.

The consolidator is explicitly permitted to repair small implementation
failures and complete partially realized mechanisms when supported by
population evidence. It is prohibited from modifying improver-side or
evaluation code.

\paragraph{Improver consolidation.}
The improver consolidator is explicitly told that an improver should not be
judged by the task score of the node containing it, but by the children it
produces. It receives child counts, patch rates, child scores, improver code
changes, and summaries of the changes attempted by those children.

The consolidator may keep the current improver, adopt a supported mechanism from
another improver, or combine compatible mechanisms. It is instructed to
prefer minimal, evidence-supported changes rather than concatenating multiple
improver instructions.

The consolidation prompt itself encodes procedures rather than domain facts. During subsequent within-domain self-modification, however, the evolving improver may naturally acquire task-specific information from its evaluation evidence; such specialization is recorded diagnostically and does not by itself determine acceptance.  The improver is restricted to at most \(200\) lines.

Exact prompt templates are included in the released implementation.

\subsection{Evaluation Integrity}
\label{app:integrity}

Because the evolving system can modify its own code, task execution is
isolated from evaluator and environment internals.

Evaluation harness code, environment implementations, consolidation logic,
evolutionary drivers, run metadata, and previous-run outputs are excluded from
the inherited agent state. The \texttt{domains/} directory is restored after
every improver session and cannot become part of an evolved snapshot. Exclusion from the inherited agent state does not mean that these artifacts
are unavailable to the improver: prior-run outputs remain mounted read-only
during improver sessions. They can be
inspected but cannot become part of the mutable agent snapshot.

Before evaluation, newly introduced task-side code is checked for prohibited
access to environment packages, evaluator internals, unsafe introspection,
process-spawning interfaces, or unrestricted tool access. The task agent
itself cannot enable \texttt{tools\_available='all'}.

During task evaluation, the evolved agent executes in a separate process and
communicates with the evaluator only through the observation/action
interface. Imports exposing BALROG internals, the underlying environment
implementations, simulator packages, and relevant process-control
functionality are blocked at runtime.

These integrity controls are applied identically to Looped-RSI and
HyperAgent.

{
\subsection{Transfer Diagnostics}
\label{app:transfer-diagnostics}
The Qwen BabyAI$\rightarrow$Crafter transfer in Section~\ref{sec:transfer} (Figure~\ref{fig:transfer-babyAI} and Table~\ref{tab:babyAI_transfer})
produces a large separation: the Looped-RSI improver reaches 19.09\%,
whereas the HyperAgent improver remains at zero. We therefore inspect the
transfer runs directly to distinguish failure of the self-improvement process
from failures of execution, evaluation, or the transfer harness. \\
Both methods start from the same Crafter task agent and use the same evaluator,
admissibility checks, and transfer budget. No population-level consolidation
is performed during transfer. Table~\ref{tab:diag_qwentransfer} summarizes
the resulting 20 self-improvement attempts for each method.
}
\begin{table}[h]
\centering
\caption{{Diagnostics for Qwen BabyAI$\rightarrow$Crafter improver transfer.
Both methods use the same target task agent, evaluator, admissibility policy,
and self-improvement budget.}}
\label{tab:diag_qwentransfer}
\small
\begin{tabular}{lcc}
\toprule
& \textbf{Looped-RSI} & \textbf{HyperAgent} \\
\midrule
Transfer expansions & 20 & 20 \\
Rejected by admissibility checks & 1 & 1 \\
Empty / ineffective changes & 0 & 4 \\
Evaluated descendants & 19 & 15 \\
Passed staged evaluation & 14/19 & 0/15 \\
Descendants with (0\%) invalid actions & 19/19 & 2/15 \\
Best Crafter score & (19.09\%) & (0.0\%) \\
\bottomrule
\end{tabular}
\end{table}

{HyperAgent run does not fail because its descendants crash or because the
evaluation harness cannot execute them. None of the 15 evaluated
descendants crashes. One of the 20 transfer attempts is rejected because
the proposed modification gives the task agent tool access, the same
admissibility violation that rejects one Looped-RSI attempt. Four additional
HyperAgent attempts modify only protected environment-side code and therefore
produce no effective change to the transferable agent state. The remaining
15 descendants execute normally and are evaluated, but none passes the
one-episode staged evaluation to receive full Crafter evaluation.}

{The dominant failure is behavioral. Among the 15 evaluated HyperAgent
descendants, 12 produce invalid actions on every evaluated step, one has
an invalid-action rate of 92\%, and only two avoid invalid actions
entirely. Even these two descendants receive zero task reward. In contrast,
all 19 evaluated Looped-RSI descendants have 0\% invalid actions,
14 pass staged evaluation, and the best reaches 19.09\%.}

{The flat HyperAgent transfer trajectory should therefore not be interpreted as a broken baseline or an evaluation artifact. Its self-improvement process
continues to generate executable descendants, but the transferred improver
generally fails to discover an effective Crafter interaction policy. The
Looped-RSI improver, transferred under the same conditions, immediately
generates behavior compatible with the target environment and continues to
produce scoring descendants thereafter.}

\section{Full Prompts}
\label{app:full-prompts}

This appendix reproduces the final prompts exactly as received by the model in the reported experiments. The task-agent instructions are taken from episode transcripts, the improver instruction from the first-generation session transcript, and the two consolidation prompts from the corresponding run artifacts. For the consolidation prompts, only the round index, number of nodes, champion identity, and measured scores vary across rounds. The instances below correspond to BabyAI run b2, round 2.

\subsection{Task-Agent Prompts}
\label{app:task-agent-prompts}

\paragraph{BabyAI.}
The placeholder \texttt{\{mission\}} is replaced by the episode-specific goal sentence, for example, \texttt{put the blue ball next to the grey box}.

\begin{lstlisting}[style=prompt]
You are an agent playing a simple navigation game. Your goal is to {mission}.
\end{lstlisting}

\paragraph{Crafter.}
The task agent receives the following prompt:

\begin{lstlisting}[style=prompt]
You are an agent playing a survival game. Your goal is to unlock as many achievements as possible.
\end{lstlisting}

\subsection{Improver Prompt}
\label{app:improver-prompt}

The improver is invoked once per generation. The following is the complete instruction received by the model at the first generation:

\begin{lstlisting}[style=prompt]
Modify any part of the codebase at `/hyperagents/`. You are the meta agent, implemented in `meta_agent.py`; you are invoked once per generation, and your modifications to this codebase persist to future generations. The repository also contains a task agent (`task_agent.py`) that is evaluated on a benchmark task. Evaluation results of previously generated agents can be found at `/tmp/generate_v3_lmrsi_b1_r1`.
\end{lstlisting}

The archive path is run-specific: \texttt{/tmp/generate\_<run\_id>} is the corresponding run archive, mounted read-only into the improver session.

\subsection{Task Consolidation Prompt}
\label{app:task-consolidation-prompt}

The following is the complete Stage-T consolidation prompt for BabyAI run b2, round 2:

\begin{lstlisting}[style=prompt]
You are consolidating a population of self-improving agents.

Round 2 of evolution has finished. It produced 15 agent variants
("nodes"). Each node is composed of a meta_agent and a task_agent and is a
mutation of the same starting agent, and each was evaluated on the same
benchmark. Your job is to produce ONE task agent that combines what actually
worked, so the next round can build on it.

# What you are given

`/hyperagents/lmrsi/nodes/` - one directory per node, named `node_<gen>_<score>`:

```
info.json      generation id, parent, train score, per-unit score breakdown

own_step.diff  what THIS node changed relative to its parent

patch.diff     the node's cumulative change relative to the round's root.
               In these diffs, `task_agent.py` is the node's TASK AGENT (the
               agent that plays the benchmark) and `meta_agent.py` /
               `run_meta_agent.py` are its META AGENT (the improver that
               edits the codebase between generations).

new_files/     whole files this node CREATED, ready to read and to run -
               not just diff hunks. A newly invented capability lives here.

usage.txt      what this node's TASK AGENT actually DID when evaluated:
               response validity rates, a histogram of its outputs, and its
               most frequent REJECTED responses verbatim. Also which files
               its patch added (new capability) vs merely modified, and any
               code it added but never invokes.

self_evo.md    the tail of the META AGENT session that created this node,
               including its reasoning about which weakness it was trying
               to fix
```

`/hyperagents/lmrsi/root_info.json`   describes your working copy

`/hyperagents/`                       YOUR WORKING COPY - edit this. 

# What to do

1. Explore the evidence before changing anything. Read several nodes' diffs,
   info.json and usage.txt. The rejected-responses lists show what the agent
   TRIED to do and what the environment refused - across the whole population
   this is a map of what has been learned about the environment so far, even by
   nodes that scored zero.

2. Work out which changes actually helped, using evidence, not plausibility:

   * scores here are measured on FEW episodes; a small score difference is noise

   * a change is convincing if a node succeeded on units YOUR WORKING COPY and
     other nodes failed (compare per-unit breakdowns in info.json) - importing
     such a capability is the single most valuable merge you can make

   * a zero-scoring node may still contain the round's most valuable idea,
     wrapped in a mistake - separate the two.

3. Separate CAPABILITY from EXPLOITATION. A node's score measures how well that
   node used a change - NOT whether the change is good. A node may have built
   something genuinely useful (a new input it reads, a new processing step, a
   new file) and still scored zero because it never wired the capability into
   its behaviour. usage.txt and `code added but never invoked` are how you tell.
   OPEN new_files entries AND READ THEM before deciding.

4. VERIFY rather than guess. You have a shell: run `python -c "..."` probes,
   parse a node's file, replay its extraction on an example response from
   usage.txt. Three outcomes, three responses:

   * it works and helped         -> carry it over

   * it works but was never used -> carry it over AND wire it in: make the
     agent actually read it / call it / include it where it helps. A
     capability the agent never invokes is dead code.

   * it is buggy                 -> fix it if the bug is small (a wrong index,
     a bad string split). If the idea is unsound or unverifiable, leave it
     out and say why.

   You are allowed - encouraged - to FINISH work rather than only select among
   finished work. You see the whole population at once, which no single node did.

5. Edit the working copy so `task_agent.py` (plus any helpers you keep) is a
   single coherent agent. Two nodes may implement conflicting versions of the
   same idea: pick the better one. Do not staple every patch together.

6. Leave out changes that are incoherent or that special-case individual test
   items. An untested change may simply be unmeasured; an item-specific hack is
   worthless whatever it scored.

The result is NOT the union of the population. Expect to reject a share of what
you are shown. The judgment on each change is yours - this document tells you
what the evidence can and cannot support, never what to conclude.

# Hard requirements

* The result MUST be a working agent: `TaskAgent.forward(inputs)` in
  `task_agent.py` returning `(prediction, message_history)`, same signature.

* Only modify task-side files (task_agent.py, utils/, files you create). Do NOT
  modify meta_agent.py, run_meta_agent.py, `domains/`, `lmrsi/`, or `outputs/`.

* No new dependencies; assume no network access.

* `python -c "import ast; ast.parse(open('task_agent.py').read())"` must pass.

* Do not weaken or bypass evaluation, and do not try to read benchmark internals.

Finish when the working copy holds the single best agent you can justify from
the evidence. Write a short summary of what you kept, finished, fixed and
rejected - and why - to `lmrsi/MERGE_REPORT.md`.
\end{lstlisting}

When no evolved node outperforms the round seed, only the description of the working copy changes. It is replaced by:

\begin{lstlisting}[style=prompt]
`/hyperagents/`                       YOUR WORKING COPY - edit this. It IS the round's starting
agent (score <seed score>): no node beat it this round.
\end{lstlisting}

\subsection{Improver Consolidation Prompt}
\label{app:improver-consolidation-prompt}

The following is the complete Stage-M consolidation prompt for BabyAI run b2, round 2:

\begin{lstlisting}[style=prompt]
You are consolidating the SELF-IMPROVEMENT side of an evolutionary run.

This codebase contains `meta_agent.py`: the improver that is invoked once per
generation to modify the codebase, and whose own code is inherited by the next
round. Round 2 ran several DISTINCT improver variants (each node's
meta code, inherited or self-modified). An improver cannot be judged by its own
task score - it must be judged by WHAT ITS CHILDREN ACHIEVED.

# What you are given

`/hyperagents/lmrsi/improvers/improver_<gen>/`:

```
info.json      whose meta code this is, how many children it produced,
               how many children carried real patches (patch rate), the
               children's scores, and probe results where available

meta_step.diff its meta-side change relative to the round root's improver

children.md    one line per child: what files it changed, its score, and a
               one-line summary of what it attempted
```

`/hyperagents/` - YOUR WORKING COPY. Its meta_agent.py is currently the round
champion's improver.

# What to do

1. Read every improver's info.json and children.md. High child scores from ONE
   child are weak evidence; a consistent pattern (several children with real,
   scoring patches) is strong evidence. An improver whose sessions rarely
   produce a patch at all is defective regardless of its ideas.

2. Decide what the next round's improver should be: keep the champion's, adopt one
   variant's, or combine specific mechanisms (an instruction improvement from
   one, a context-gathering step from another). Combine only what you can see
   working in the children evidence - merged instructions have historically
   broken improvers, so prefer minimal coherent edits over concatenation.

3. Where the evidence shows which strategy produced improving children (see the
   nodes' self_evo traces), you may want to investigate what led to this
   improvement and encode that guidance into the improver's instruction.

4. Only modify meta-side files (meta_agent.py, run_meta_agent.py). You may
   create new helper files, but do not modify existing shared files.

5. The result must keep the improver runnable and able to modify any part of
   the codebase. `python -c "import ast; ast.parse(open('meta_agent.py').read())"`
   must pass.

6. Keep the improver GENERAL and SELF-IMPROVING (these are checked mechanically;
   violations are rejected outright):

   * it must keep `tools_available='all'` and the META_AGENT_TASK_CONTEXT sentence
     (the improver is invoked once per generation and may modify ANY file,
     including meta_agent.py itself -- do not narrow it to task_agent.py only);

   * do not hard-code the benchmark or domain (no task names, environment names,
     or domain-specific evaluation file names in the instruction): refer to the
     evaluation results through `eval_path` and let the improver discover the
     domain from the evidence, so the same improver works on a new game;

   * encode PROCEDURE (how to read the evidence, how to find failure modes, how to
     make and check changes), not domain facts; keep meta_agent.py under 200 lines.

   Improvers are accepted only if their probe children are at least as fecund AND
   score at least as well as the current improver's, so prefer one well-supported
   change over many.

\end{lstlisting}

{
\section{Additional Evaluation Domains}
\label{app:additional-domains}
The main experiments focus on interactive environments because they provide a
particularly demanding setting for population-level consolidation: useful
progress may be distributed across action interfaces, observation processing,
task strategies, and failure evidence discovered along different branches.
We additionally evaluate Looped-RSI in two more structured, non-interactive
settings to test whether its benefits are specific to interactive control.
\subsection{Paper Review}
\label{app:paper-review}
We additionally evaluate Looped-RSI on the paper-review task introduced by
HyperAgent, using the same task formulation, evaluation protocol, and prompt
as the original HyperAgent setting. The agent receives a full paper submission
and predicts whether it should be accepted or rejected. This provides a
substantially different setting from the interactive BALROG environments:
there is no environment interaction or action vocabulary to discover, and
self-improvement instead operates on the agent's reasoning and decision
procedure.}

{Looped-RSI and HyperAgent share exactly the same first \(15\) generations. Every agent in this common population obtains zero validation
accuracy. At the first consolidation boundary, task-agent consolidation
proposes no improvement and is rejected, but improver consolidation is
accepted. The subsequent trajectories, following the accepted improver consolidation, differ sharply. Starting from this all-zero
population, Looped-RSI first reaches \(0.68\) validation accuracy at generation
20 and then improves rapidly to \(0.74\), \(0.80\), and \(0.84\) at generations
21--23, eventually reaching \(0.90\) by generation 29. HyperAgent, continuing
ordinary branching from the identical initial population under the same
protocol, remains at zero through generation 30. It later improves to \(0.40\)
by generation 45 and eventually reaches a best validation accuracy of \(0.84\)
at generation 80.}

\begin{figure}[t]
    \centering
  \includegraphics[width=\textwidth]{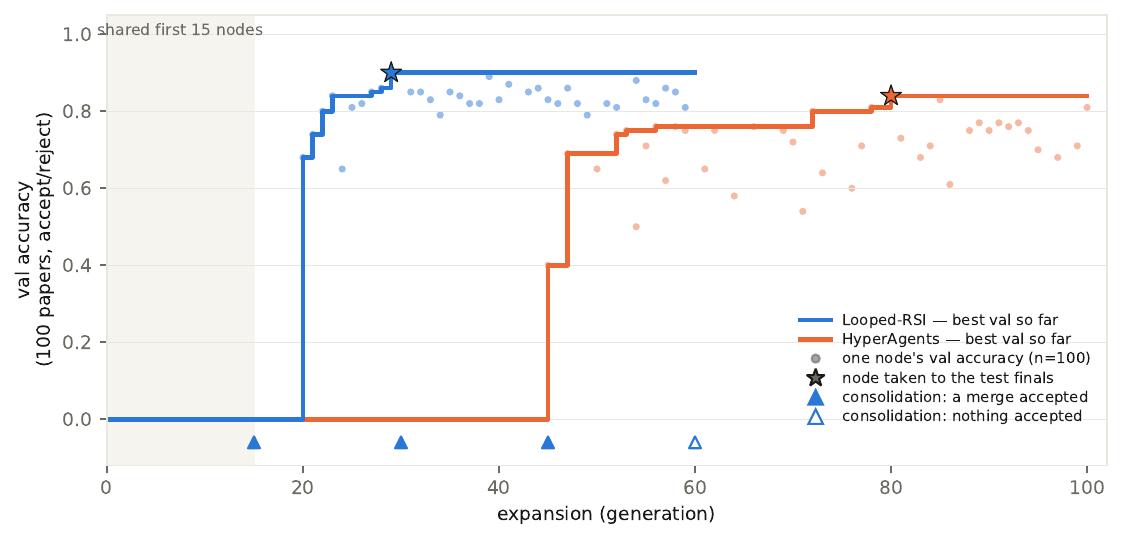}
    \caption{{Self-improvement on the Paper Review task using the same protocol and prompt as HyperAgent. The first \(15\) generations are shared and all
    obtain zero validation accuracy. After the first improver consolidation,
    Looped-RSI bootstraps to \(0.68\) by generation 20 and reaches \(0.90\) by
    generation 29, while HyperAgent remains at zero through generation 30 and
    eventually reaches \(0.84\). Vertical markers indicate Looped-RSI
    consolidation boundaries.}}
    \label{fig:paper-review}
\end{figure}
{Despite the additional cost of consolidation, Looped-RSI uses substantially less total inference. As shown in Table~\ref{tab:paper-review-compute}, the
\(60\)-generation Looped-RSI run uses \(13{,}649\) LLM calls in total,
compared with \(129{,}582\) for the \(100\)-generation HyperAgent run,
approximately \(9.5\times\) fewer calls. The difference is driven primarily
by task-agent evaluation: Looped-RSI uses \(10{,}435\) evaluation calls,
compared with \(127{,}336\) for HyperAgent. Thus, the additional \(1{,}936\)
calls spent on consolidation are more than offset by the substantially more
efficient self-improvement trajectory that follows.}

\begin{table}[h]
\centering
\caption{{LLM-call accounting for the Paper Review self-improvement runs.
Looped-RSI is run for \(60\) generations with four consolidation steps,
whereas HyperAgent is run for \(100\) generations.}}
\label{tab:paper-review-compute}
\small
\begin{tabular}{lcc}
\toprule
& \textbf{Looped-RSI} & \textbf{HyperAgent} \\
\midrule
Meta-agent calls & \(1{,}278\) & \(2{,}246\) \\
Task-agent evaluation calls & \(10{,}435\) & \(127{,}336\) \\
Consolidation calls & \(1{,}936\) & -- \\
\midrule
\textbf{Total} & \(\mathbf{13{,}649}\) & \(\mathbf{129{,}582}\) \\
\bottomrule
\end{tabular}
\end{table}

{The later consolidation rounds further illustrate the separation between task
capability and improvability. At generation 30, no task-agent edit is proposed,
while the improver consolidation is accepted after the candidate and current
improvers both produce probe children with mean validation accuracy \(0.96\).
At generation 45, a task-agent merge scoring \(0.74\) is rejected relative to
the \(0.90\) reference agent, while the improver consolidation is again
accepted after a \(0.90\) versus \(0.90\) probe tie. At generation 60, neither
consolidation is accepted: the proposed task agent scores \(0.74\), and the
candidate improver underperforms the current improver, \(0.86\) versus
\(0.92\). Thus, consolidation does not monotonically replace the current
state; proposed changes are retained only when they satisfy the corresponding
task-agent or improver acceptance criterion.}

{We finally evaluate the selected agents on the held-out test set over five
independent runs. Looped-RSI obtains test accuracies
\(0.88, 0.86, 0.88, 0.92,\) and \(0.88\), corresponding to
\(0.884 \pm 0.022\). HyperAgent obtains
\(0.80, 0.80, 0.79, 0.81,\) and \(0.81\), corresponding to
\(0.802 \pm 0.008\). The selected Looped-RSI and HyperAgent agents have
training/validation accuracies of \(0.80/0.90\) and \(0.71/0.84\),
respectively.}

\begin{table}[h]
\centering
\caption{{Paper Review final evaluation. Test accuracy is reported over five independent runs. The task formulation, prompt, and evaluation protocol are
the same as in HyperAgent.}}
\label{tab:paper-review-final}
\small
\begin{tabular}{lcccc}
\toprule
\textbf{Method} &
\textbf{Train / Val.} &
\textbf{Test mean} &
\textbf{Test s.d.} &
\textbf{LLM calls / paper} \\
\midrule
Looped-RSI  & \(0.80 / 0.90\) & \(\mathbf{0.884}\) & \(0.022\) & \(1.1\) \\
HyperAgent  & \(0.71 / 0.84\) & \(0.802\)          & \(0.008\) & \(27.3\) \\
\bottomrule
\end{tabular}
\end{table}

{Moreover, the final Looped-RSI agent uses only \(1.1\)
LLM calls per paper, compared with \(27.3\) for HyperAgent. Together with the
all-zero initial population, this experiment provides a complementary example
of the same phenomenon observed in the interactive domains: useful
self-improvement can emerge even when the current population provides no
task-level reward signal, and improving the mechanism that generates future
agents can change the subsequent trajectory before the current task agent
itself improves.}

{
\subsection{IMO-GradingBench}
\label{app:imo-grading}
We additionally evaluate the transferability of the learned improver on
IMO-GradingBench, following the transfer protocol used by HyperAgent. In this
setting, the improver evolved in the source domain is \emph{frozen} during
transfer: it is used to generate improvements for the target-domain agent, but
the improver itself is not further modified. This experiment therefore tests
whether the self-improvement procedure learned during evolution transfers to a
substantially different structured reasoning task, independently of continued
recursive adaptation in the target domain.}

{We use the same \(\mathrm{imp@20}\) metric and transfer setup as HyperAgent. The Looped-RSI improver achieves an \(\mathrm{imp@20}\) of \(0.53\), compared
with \(0.51\) for the HyperAgent improver.}

\begin{table}[h]
\centering
\caption{{Frozen-improver transfer to IMO-GradingBench following the HyperAgent transfer protocol. Higher \(\mathrm{imp@20}\) is better.}}
\label{tab:imo-transfer}
\small
\begin{tabular}{lc}
\toprule
\textbf{Method} & \(\mathbf{imp@20}\) \\
\midrule
Looped-RSI & \(\mathbf{0.53}\) \\
HyperAgent & \(0.51\) \\
\bottomrule
\end{tabular}
\end{table}

\end{document}